\documentclass{midl} 

\usepackage{mwe} 
\usepackage{soul}
\usepackage{booktabs}
\usepackage{graphicx}
\usepackage{amsmath, amssymb}
\usepackage{multirow}
\usepackage{float}
\usepackage[normalem]{ulem}

\usepackage{xcolor}

\newcommand{\tabfont}{\footnotesize}            
\newcommand{\tabsep}{3pt}                       
\newcommand{\sd}[1]{\,$\pm$#1}                  
\newcommand{\fitwidth}[1]{\resizebox{\textwidth}{!}{#1}} 

\providecommand{\tabfont}{\footnotesize}          
\providecommand{\tabsep}{3pt}                     
\providecommand{\sd}[1]{\,$\pm$#1}                
\providecommand{\mcell}[4]{\begin{tabular}{@{}c@{}}#1\sd{#2}\\\ci{#3}{#4}\end{tabular}}
\ifdefined\fitpagebox\else\newsavebox{\fitpagebox}\fi
\providecommand{\fitpage}[1]{%
  \sbox{\fitpagebox}{#1}%
  \ifdim\numexpr(\ht\fitpagebox+\dp\fitpagebox)*\linewidth/\wd\fitpagebox\relax sp>0.92\textheight
    \resizebox*{!}{0.92\textheight}{\usebox{\fitpagebox}}%
  \else
    \resizebox{\linewidth}{!}{\usebox{\fitpagebox}}%
  \fi}

\providecommand{\tabfont}{\footnotesize}
\providecommand{\tabsep}{3pt}
\providecommand{\cicell}[3]{\begin{tabular}{@{}c@{}}#1\\\ci{#2}{#3}\end{tabular}}  
\ifdefined\cellcolor\providecommand{\indom}{\cellcolor{black!8}}\else\providecommand{\indom}{}\fi 
\providecommand{\fitwidth}[1]{\resizebox{\textwidth}{!}{#1}}
\ifdefined\fitpagebox\else\newsavebox{\fitpagebox}\fi
\providecommand{\fitpage}[1]{%
  \sbox{\fitpagebox}{#1}%
  \ifdim\numexpr(\ht\fitpagebox+\dp\fitpagebox)*\linewidth/\wd\fitpagebox\relax sp>0.92\textheight
    \resizebox*{!}{0.92\textheight}{\usebox{\fitpagebox}}%
  \else
    \resizebox{\linewidth}{!}{\usebox{\fitpagebox}}%
  \fi}

\title[Do Foundation Models Improve Diabetic Retinopathy Lesion Segmentation?]{Do Foundation Models Improve Diabetic Retinopathy Lesion Segmentation? A Controlled Multi-Dataset Validation} 

\midlauthor{\Name{Kerol Djoumessi\nametag{$^{1,2}$}} \orcid{0009−0004−1548−9758} \Email{kerol.djoumessi@uni-tuebingen.de}\\ 
\addr $^{1}$ University of Tübingen, Tübingen, Germany \\
\addr $^{2}$ African Institute for Mathematical Sciences, Research and Innovation Centre, Kigali, Rwanda \\
\Name{Jeremiah Fadugba\nametag{$^{3}$}} \orcid{0009-0008-1526-4195} 
\Email{jeremiah.fadugba@uct.ac.za} \\
\addr $^{3}$ Department of Mathematics and Applied Mathematics, University of Cape Town, South Africa 
}

\begin{document}

\maketitle


\begin{abstract}   
    Diabetic retinopathy (DR) lesion segmentation can make the evidence behind a grade inspectable, but annotations are scarce, and results rarely leave the dataset a model was trained on. Foundation models pretrained on retinal or medical images promise to relax this bottleneck, yet their benefit has not been separated from differences in architecture and training. We train 15 configurations (ResNet-50 CNNs, nnU-Net, transformers and four foundation-model encoders: FLAIR, RETFound, MedSAM, RetSAM) on IDRiD, DDR and FGADR with three seeds under one protocol (nnU-Net with its own pipeline), including two encoder pairs that differ only in their initial weights. We evaluate them in-domain, on three external datasets (MAPLES-DR, e-ophtha, DIARETDB1), across predicted image-quality strata and under synthetic degradations, with paired bootstrap tests. No foundation model outperformed the best standard model in-domain: nnU-Net and SegFormer were the only models not significantly worse than the best on all three datasets, retinal pretraining gave no consistent gain over matched ImageNet encoders, and freezing the encoder never improved mAUPR. In external evaluation, nnU-Net was never significantly outperformed in any of the nine train--test pairs, RETFound improved over its ImageNet counterpart on MAPLES-DR and e-ophtha but not on DIARETDB1, and in-domain rank predicted external rank after training on DDR but not on FGADR. Pooling the three training sets matched or exceeded the best single training set on every external test set for all five models tested, significantly in 6 of 15 comparisons. Strong defocus degraded every model most, and microaneurysm AUPR stayed below 19\% on DDR and FGADR. We release splits, weights and code at \url{https://github.com/jerofad/retina-lesion-benchmark}.
\end{abstract}


\section{Introduction}
    \label{sec:intro}
    Diabetic retinopathy (DR) is a microvascular complication of diabetes in which damage to the retinal microvasculature produces retinal lesions such as microaneurysms (MAs), haemorrhages (HEs), hard exudates (EXs), and soft exudates (cotton-wool spots; SEs), which accumulate as the disease progresses and can threaten vision if not treated in time \cite{wong2018guidelines}. About one in five people with diabetes has DR, and about one in sixteen has vision-threatening DR \cite{teo2021global}. DR grading from colour fundus photographs is largely manual and based on lesion type, number, and location. Microaneurysms are the earliest visible sign, and proliferative DR is defined by neovascularisation \cite{wilkinson2003proposed}. Several decisions depend on lesion location and count, not just on their presence: severe non-proliferative DR is defined in part by haemorrhage counts across retinal quadrants, and macular oedema severity in part by the proximity of exudates to the centre of the macula \cite{wilkinson2003proposed}. 
    
    Lesion segmentation makes the lesion evidence for each grade visible and inspectable, which may aid clinical review. Pixel-level lesion masks are also needed to check which image regions a model relies on. Saliency maps of DR classifiers have been compared with expert annotations \cite{ayhan2022clinical}, and the regions highlighted by inherently interpretable DR models localised lesions with high precision \cite{donteu2023sparse, djoumessi2025inherently}, but with all lesion types pooled. Extending such checks beyond the few hundred manually annotated images, and resolving them per lesion type, requires segmentation models whose per-lesion error rates, including false positives on lesion-free images, are known.

    Progress in DR lesion segmentation is limited in part by the scarcity of pixel-level annotations. Most public fundus datasets provide only image-level grades, and the few that include lesion masks are small and annotated under varying protocols \cite{krzywicki2023global}. The most widely used, IDRiD, contains $81$ annotated high-resolution images from a single camera and clinic, and all $27$ images in its test set show DR, so false positives on healthy eyes cannot be measured \cite{porwal2018indian}. Larger datasets such as DDR \cite{li2019diagnostic} and FGADR \cite{zhou2020benchmark} differ in camera, population and annotation protocol, and their labelling styles range from fine to coarse \cite{playout2024cross}. Annotations also disagree within a dataset: when three senior ophthalmologists independently annotated the same 51 MAPLES-DR images, $38\%$ of the lesions marked by one observer were missed by the others, and the mean inter-observer IoU was $0.47$ \cite{lepetit2026retinal}. Models are usually trained and evaluated on data from the same distribution \cite{porwal2020idrid, huang2022rtnet}.

    Foundation models (FMs) promise to relax the data bottleneck. RETFound continues masked-autoencoder pretraining from ImageNet weights on unlabelled colour fundus photographs \cite{zhou2023foundation}, FLAIR aligns fundus images with expert text descriptions \cite{silva2025foundation}, MedSAM adapts the Segment Anything Model to medical images \cite{kirillov2023segment, ma2024segment}, and RetSAM is trained for segmentation on more than 200,000 fundus images \cite{wang2026general}. 
    Their benefits have been shown mainly for image-level classification, or on segmentation benchmarks that pool many targets \cite{zhou2023foundation, silva2025foundation, wang2026general}, and for classification, ImageNet-pretrained encoders matched or exceeded retinal FMs in two recent benchmarks \cite{arellano2025evaluating, restrepo2026focus}. 
    
    DR lesions are a harder test than image-level classification: they are small and numerous, they are labelled inconsistently across and within datasets, and their clinical meaning depends on location. Existing comparisons leave four gaps. First, pretraining data are confounded with encoder architecture, input resolution and decoder, so gains cannot be attributed to pretraining. Second, apart from one cross-dataset study with a fixed U-Net \cite{playout2024cross}, evaluation is in-domain, without image-quality strata, synthetic corruptions or confidence intervals. Third, foundation-model pretraining corpora overlap with the public lesion benchmarks: FLAIR's includes IDRiD, DDR, e-ophtha and DIARETDB1 images, and RetSAM was trained with pseudo-labels on all 13,673 DDR images, from which the DDR lesion test split is drawn, and on DIARETDB1 and MESSIDOR, while the training data of its public checkpoint are not documented \cite{li2019diagnostic, silva2025foundation, wang2026general}. Results on these datasets are therefore not necessarily held out for these models. Finally, published results used different image resolutions, loss functions and other training settings, so they are not comparable across papers; in 3D medical image segmentation, controlled re-evaluation showed that many reported gains over well-configured U-Net baselines did not hold \cite{isensee2024nnu}.

    This work is a controlled validation study of CNN, transformer and foundation-model-initialised networks for DR lesion segmentation under a common training and evaluation protocol. We ask three questions. (Q1) Do foundation models pretrained on retinal or medical images segment DR lesions better than standard models and than the same encoder initialised from ImageNet, and does fine-tuning the encoder matter? (Q2) How much in-domain performance carries over to external datasets, and does pooling the training sets help? (Q3) How does performance change with image quality and synthetic degradation? 
    Our contributions are:
    \begin{itemize}
        \item A controlled benchmark of 15 configurations trained on IDRiD, DDR and FGADR with three seeds and evaluated in-domain and on three external datasets with paired bootstrap tests. No foundation model outperformed the best standard model in-domain, and nnU-Net was never significantly outperformed externally.
        \item Two matched encoder pairs that isolate the effect of pretraining, and a comparison of full fine-tuning with frozen encoders. Retinal pretraining gave no consistent in-domain gain, RETFound transferred better than its ImageNet counterpart on two of three external datasets, and freezing never improved mAUPR.
        \item Analyses of what transfers: pooling the training sets improved external mAUPR over the best single training set in 13 of 15 comparisons and was never significantly worse; in-domain rank predicted external rank after DDR but not after FGADR training; defocus degraded every model most.
        \item An audit of overlap between foundation-model pretraining data and public lesion test sets, and public splits, trained weights and evaluation code.
    \end{itemize}

\section{Related Work}
    \paragraph{DR lesion segmentation benchmarks.} 
    Pixel-level DR lesion segmentation was established as a benchmark task by the IDRiD challenge, which ranked methods by the area under the precision–recall curve (AUPR) per lesion type \cite{porwal2020idrid}. Architectures range from encoder–decoder CNNs \cite{li2019diagnostic} to transformers that model dependencies between lesions and vessels \cite{huang2022rtnet}. Across these studies, microaneurysms remain the hardest class and hard exudates reach the highest scores \cite{porwal2020idrid, huang2022rtnet}. Results are almost always reported on the official split of the training dataset, and FGADR, which has no official split, has been partitioned differently across studies \cite{zhou2020benchmark, wang2026general}.

    \paragraph{Foundation models as segmentation encoders.}
    Contrastive pretraining on fundus photographs improved lesion segmentation over random initialisation for three of four lesion types but not microaneurysms~\citep{kukavcka2021self}. Retinal and medical foundation models differ in pretraining objective and data (Sec.~\ref{sec:intro}). ViLReF compared retinal encoders under a common decoder for haemorrhages and exudates on IDRiD, Retinal-Lesions and FGADR~\citep{yang2024vilref}, and RetSAM was compared with RETFound and SAM-based models on DDR, e-ophtha, FGADR and IDRiD using in-domain Dice and precision~\citep{wang2026general}. In both, encoder architecture varies with pretraining source and evaluation is in-domain, so the effect of pretraining cannot be separated from architecture.

    \paragraph{Cross-dataset generalisation.} 
    \citet{playout2024cross} characterised five public lesion datasets and identified fine, coarse and mixed labelling styles; they trained one U-Net, selected by an extensive hyperparameter search, on all 31 combinations of training sets and compared stochastic weight averaging, model soups and ensembles. Their study fixes the architecture and reports pixel-level Dice only, without foundation models, lesion-free images or statistical comparison. 

    \paragraph{Robustness to image quality and corruptions.} Corruption benchmarks use parametrised degradations at graded severity \cite{hendrycks2019robustness}; for segmentation, robustness increased with clean performance but also depended on architecture \cite{kamann2020benchmarking}. For fundus photography, \citet{shen2020modeling} modelled uneven illumination, blur and artefacts from the imaging optics, and gradability can be predicted with public models \cite{gervelmeyer2025fundus}.

\section{Methods}
    \label{sec:methods}
    \subsection{Study design}
        We compare lesion segmentation models under a common training and evaluation protocol (Sec.\,\ref{sec:training}). Each configuration is trained on the training split of IDRiD, DDR, or FGADR, which provide pixel-level masks for four lesion types, and evaluated on the test split of the same dataset (in-domain) and on e-ophtha, MAPLES-DR, and DIARETDB1, which are used only for testing. Q1 is addressed in Sec.\,\ref{sec:in-domain-results} (all models and matched encoder pairs) and Sec.\,\ref{sec:fm-eval} (fine-tuned vs. frozen encoders), Q2 in Sec.\,\ref{sec:external-eval} (external evaluation) and Sec.\,\ref{sec:pool} (pooled training sets), and Q3 in Sec.\,\ref{sec:img-quality}.

    \subsection{Datasets}
        Table\,\ref{tab:datasets} summarises the six datasets. IDRiD~\citep{porwal2018indian} and DDR~\citep{li2019diagnostic} are used with their official splits; because IDRiD has no official validation set, we hold out $20\%$ of its training set for validation. FGADR~\citep{zhou2020benchmark} has no official split; because patient IDs are unavailable, we split its 1{,}842 images randomly at the image level into $60/20/20$ training, validation and test sets. All labels are mapped to four classes (MA, HE, EX, SE), and other labels (e.g.\ IRMA, neovascularisation, drusen) are ignored; IDRiD, DDR and MAPLES-DR are annotated at a fine level, whereas FGADR mixes fine and coarse annotations~\citep{playout2024cross}. e-ophtha~\citep{decenciere2013teleophta}, MAPLES-DR~\citep{lepetit2024maples} and DIARETDB1~\citep{kauppi2007diaretdb1} are used only for testing: MAPLES-DR and DIARETDB1 with their official test splits and e-ophtha with all images. e-ophtha annotates exudates on 82 images (35 without lesions) and microaneurysms on 381 images (233 without lesions); its microaneurysm annotations include small haemorrhages \cite{decenciere2013teleophta}. 
        DIARETDB1 provides regions marked by four experts with confidence levels rather than pixel delineations; we use regions with consensus confidence $\ge 0.75$ \cite{kauppi2007diaretdb1}, so its pixel-level reference is approximate.
        For the pooled experiment (Sec.\,\ref{sec:pool}), the three training splits are concatenated (1{,}534 images) and their validation splits are pooled for checkpoint selection.
        \begin{table}[b]
            \centering\small\setlength{\tabcolsep}{4pt}
            \caption{\textbf{Datasets and roles}. Underlined counts follow the official split. Proportion of positive pixels (over field-of-view) per lesion in the test split.}
            \label{tab:datasets}
            \begin{tabular}{@{}l|c|c|ccc|c|cccc@{}}
                \toprule
                \multirow{2}{*}{\textbf{Dataset}} & \multirow{2}{*}{\textbf{Origin}} & \multirow{2}{*}{\textbf{Camera}} & \multicolumn{3}{c|}{\textbf{\# Images}} & \multicolumn{1}{c}{\textbf{Image resolution}} & \multicolumn{4}{c}{\textbf{Positive pixels (\%)}} \\
                & & & Train & Val & Test & (Min. resolution) & MA & HE & EX & SE \\
                \midrule
                IDRiD  & India  & single  & 43 & 11 & \underline{27} & single (4288$\times$2848) & 0.14 & 1.50 & 1.55 & 0.26 \\
                DDR & China   & several & \underline{383} & \underline{149} & \underline{225} & varies (1088$\times$1380) & 0.03 & 0.98 & 0.62 & 0.05 \\
                FGADR & UAE     & n/a & 1108 & 367 & 367 & single (1280$\times$1280) & 0.39 & 1.30 & 0.79 & 0.23 \\
                \midrule
                e-ophtha  & France  & several & -- & -- & 463 & varies (960$\times$1440) & 0.01 & -- & 0.23 & -- \\
                MAPLES-DR & France  & single & -- & -- & \underline{60} & varies (1440$\times$960) & 0.16 & 0.07 & 0.25 & 0.06 \\
                DIARETDB1 & Finland & single & -- & -- & \underline{61} & single (1500$\times$1152) & 0.01 & 0.98 & 1.40 & 0.06 \\
                \bottomrule
            \end{tabular}
        \end{table}      

    \subsection{Models and matched encoder pairs}
        \label{sec:models}
        We compare 15 configurations in three groups.
        \begin{enumerate}
            \item \textbf{CNNs:} U-Net~\citep{ronneberger2015u}, U-Net++~\citep{zhou2018unet++}, FPN~\citep{lin2017feature} and DeepLabV3+~\citep{chen2018encoder}, each with an ImageNet-pretrained ResNet-50 encoder \citep[R50;][]{he2016deep}, and the 2D configuration of nnU-Net \cite{isensee2021nnu}, a self-configuring U-Net trained from scratch.
            \item \textbf{Transformers:} SegFormer with a MiT-B2 encoder~\citep{xie2021segformer} and UPerNet~\citep{xiao2018unified} with a Swin-T encoder \cite{liu2021swin}, each with its own head, and the SwinUNETR decoder \citep[SUNet;][]{hatamizadeh2021swin} with ImageNet-initialised Swin-T, ResNet-50 and ViT-L \cite{dosovitskiy2020vit} encoders.
            \item \textbf{Foundation-model encoders:} FLAIR (ResNet-50, image--text contrastive;~\citealp{silva2025foundation}), RETFound (ViT-L/16, masked autoencoding;~\citealp{zhou2023foundation}), MedSAM (ViT-B/16, promptable medical segmentation;~\citealp{ma2024segment}) and RetSAM (Swin-B, multi-target fundus segmentation;~\citealp{wang2026general}). All four use the SUNet decoder, which replaces MedSAM's prompt-based mask decoder. For the plain ViT encoders (RETFound, MedSAM), the outputs of four evenly spaced transformer blocks are upsampled with transposed convolutions to strides 2, 4 and 8, as in UNETR \citep{hatamizadeh2022unetr}, and kept at stride 16; the last is also max-pooled to stride 32 to provide the decoder's fifth scale. RetSAM is also evaluated with its own task-specific decoders (own dec.).
        \end{enumerate}

        \paragraph{Matched pairs.} To isolate the effect of pretraining, two foundation-model encoders are paired with a generic counterpart that shares the encoder architecture, the SUNet decoder, the input size and the training protocol, so that each pair differs only in the initial encoder weights: SUNet (R50, IN) vs.\ SUNet (R50, FLAIR), and SUNet (ViT-L, IN) vs.\ SUNet (ViT-L, RETFound). Because RETFound continued MAE pretraining on fundus images from MAE ImageNet weights, the ViT-L pair differs only in pretraining data; FLAIR differs from the supervised ImageNet ResNet-50 in both data and objective.

    \subsection{Training protocol}
        \label{sec:training}
        All images were cropped to the field of view~\citep{Mueller_fundus_circle_cropping}, zero-padded to square and resized to $1024\times1024$ pixels. Augmentations were horizontal and vertical flips, affine transformations (rotation within $\pm180^\circ$, scaling $0.9$--$1.1$) and brightness and contrast jitter ($\pm0.1$), each applied with probability $0.5$.

        The loss was the sum of binary cross-entropy (BCE), averaged over FOV pixels and lesion channels, and a soft Dice loss computed per image $i$ and lesion $c$ over FOV pixels $x$:
        \begin{equation}
          \mathcal{L}_{\mathrm{Dice}} = \frac{1}{|\mathcal{P}|}\sum_{(i,c)\in\mathcal{P}}
          \left(1 - \frac{2\sum_{x} p_{icx}\, y_{icx} + 2}{\sum_{x} p_{icx} + \sum_{x} y_{icx} + 2}\right),
        \end{equation}
        where $\mathcal{P}$ is the set of all image--lesion pairs in the batch. 
        All other models except nnU-Net were trained for 100 epochs with a batch size of 4 using AdamW (learning rate $3\times10^{-4}$, weight decay $10^{-4}$), gradients clipped at an $\ell_2$ norm of 1 and a cosine schedule without warm-up, and the checkpoint with the highest validation mAUPR was evaluated. Each configuration, nnU-Net included, was trained with three seeds, which change the initialisation of new layers, the data order and the augmentations. The decoder-only regime (Sec.\,\ref{sec:fm-eval}) freezes the encoder at its pretrained weights and keeps all other settings. nnU-Net used its self-configured 2D pipeline on the same images and splits: the default trainer (1{,}000 epochs of 250 iterations), one fold trained on our training split and validated on our validation split, patches covering the whole image ($896\times1024$ for IDRiD after nnU-Net cropped zero padding), test-time mirroring, and the final checkpoint at epoch 1{,}000.
        
    \subsection{Evaluation}
        \label{sec:eval}
        Following the IDRiD challenge~\citep{porwal2020idrid}, we threshold predicted probabilities at $t_k=k/K$, $k=0,\dots,K$, pool counts over all test pixels and compute precision $P_k$, recall $R_k$ and $\mathrm{AUPR}_c$ for each lesion class $c$:
        \begin{equation*}
            P_k=\frac{TP_k}{TP_k+FP_k},\qquad R_k=\frac{TP_k}{TP_k+FN_k},\qquad
            \mathrm{AUPR}_c=\sum_{k=0}^{K}\left(R_k-R_{k+1}\right)P_k,\quad R_{K+1}=0 .
        \end{equation*}
        
        Lesion-free images contribute only negatives, so their false positives lower $\mathrm{AUPR}_c$. mAUPR averages the annotated classes (EX and MA on e-ophtha). As AUPR depends on lesion prevalence, models are compared only within a test set. AUPR ($\times100$) is the primary metric; Dice at the source-validation threshold (App.\,\ref{app:dice}) is reported in Apps.~\ref{app:in-domain}--\ref{app:external-eval}.

        \paragraph{Image quality and synthetic degradation.} Five models are analysed in-domain: nnU-Net and SegFormer, the only models in the in-domain top group on all three datasets, and RetSAM (own decoder), MedSAM and RETFound, the foundation models with the best mean external rank. Each test image is scored with the gradability ensemble of the fundus image toolbox~\citep{gervelmeyer2025fundus}, and mAUPR is recomputed on nested subsets with predicted gradability $q \geq t$ ($t = 0$ to $0.95$ in steps of $0.05$); subsets with fewer than 20 images are shown in grey and not interpreted. Separately, test images are degraded by defocus blur, uneven illumination and haze~\citep{shen2020modeling} at three severities each.

    \subsection{Statistical analysis}
        \label{sec:stats}
        We quantify uncertainty with a two-level bootstrap ($B=2{,}000$): each replicate resamples the test images with replacement and, for each model, its three seeds with replacement; the pooled metric is recomputed for each resampled seed and averaged. All models share the same image resamples, so comparisons are paired. Percentile 95\% confidence intervals are given in the appendix. Within each column of Tables~\ref{tab:indomain} and~\ref{tab:external-results} (one training set and one test set), each model is compared with the model with the highest mean by a two-sided paired bootstrap test on the replicate differences, and $p$-values are corrected across the models in that column with Holm's method~\citep{holm1979simple}; underlined values are not significantly different from the best (adjusted $p \geq 0.05$). Because tests are paired, a model can differ significantly from the best while a model with a lower mean does not, if its per-image differences from the best are more variable. The same test compares fine-tuned with frozen encoders (Tab.\,\ref{tab:fm-results}; Holm across the four encoders in each column) and pooled with single-source training (Fig.\,\ref{fig:pooled}; in-domain against the model trained on the same dataset, externally against the mean and the best of the three single-source models). Matched-pair differences and Spearman correlations between in-domain and external mAUPR (across the 15 models) are reported descriptively. Standard deviations (SD) in the main tables reflect training variability only; they exclude test-set sampling uncertainty, which is largest for IDRiD (27 images) and MAPLES-DR (60).
        
\section{Results}
    \label{sec:results}
    \subsection{No foundation model outperforms the best standard model in-domain}
        \label{sec:in-domain-results}
        \begin{table}[t] 
    \centering
    \tabfont
    \setlength{\tabcolsep}{\tabsep}
    \caption{In-domain AUPR (\%), mean of three seeds ($\pm$SD for mAUPR; per-lesion SD and 95\% CIs in App.~\ref{app:in-domain}). \textbf{Bold}: best; \underline{underlined}: not significantly different (Holm-adjusted $p \ge 0.05$). $^\S$: DDR test images in RetSAM's pretraining data; $^\delta$: IDRiD, DDR images in FLAIR's. SUNet: SwinUNETR; R50: ResNet-50; IN: ImageNet.}
    \label{tab:indomain}
    \fitwidth{%
    \begin{tabular}{l *{15}{c}}
        \toprule
         & \multicolumn{5}{c}{DDR} & \multicolumn{5}{c}{IDRiD} & \multicolumn{5}{c}{FGADR} \\
        \cmidrule(lr){2-6}\cmidrule(lr){7-11}\cmidrule(lr){12-16}
        Method & mAUPR & EX & HE & SE & MA & mAUPR & EX & HE & SE & MA & mAUPR & EX & HE & SE & MA \\
        \midrule
        U-Net (R50) & 27.8\sd{2.4} & 52.8 & 25.4 & 16.2 & \underline{16.8} & 59.6\sd{0.9} & \underline{80.1} & 61.3 & \underline{54.5} & \underline{42.7} & \underline{42.4}\sd{0.5} & \underline{66.1} & \underline{61.8} & 29.5 & \underline{12.4} \\
        U-Net++ (R50) & 28.2\sd{0.5} & 53.1 & 24.6 & 18.7 & \underline{16.3} & \underline{61.0}\sd{1.1} & \textbf{84.4} & 62.3 & \underline{54.4} & \underline{42.8} & \underline{42.8}\sd{0.5} & \underline{65.9} & \underline{62.6} & 30.1 & \underline{12.5} \\
        DeepLabV3+ (R50) & 26.3\sd{1.6} & 49.8 & 22.2 & 19.4 & 13.7 & 60.6\sd{1.6} & \underline{80.5} & 67.4 & \underline{54.7} & 39.7 & \underline{43.2}\sd{0.9} & \underline{65.0} & 61.8 & 29.9 & \underline{16.2} \\
        FPN (R50) & 30.0\sd{1.2} & 55.1 & 42.6 & 16.3 & 5.8 & 60.4\sd{1.0} & \underline{79.3} & \underline{68.6} & \underline{55.2} & 38.7 & \underline{43.9}\sd{0.6} & \underline{65.8} & \textbf{63.6} & 30.0 & \underline{16.4} \\
        nnU-Net (2D) & \textbf{44.6}\sd{0.1} & \textbf{63.7} & \underline{48.7} & \textbf{47.4} & \textbf{18.6} & \underline{59.1}\sd{1.1} & \underline{73.6} & 62.1 & \underline{63.7} & 36.8 & \textbf{45.0}\sd{0.3} & \underline{64.6} & \underline{61.6} & \textbf{37.2} & \textbf{16.7} \\
        \midrule
        SegFormer & \underline{42.4}\sd{1.1} & 59.9 & \underline{51.4} & \underline{42.6} & \underline{15.5} & \textbf{65.8}\sd{0.7} & \underline{80.0} & \underline{69.4} & \textbf{73.1} & 40.5 & \underline{44.2}\sd{0.7} & \textbf{66.3} & \underline{63.0} & 31.8 & \underline{15.6} \\
        UPerNet (Swin-T) & 36.9\sd{2.3} & 57.6 & \underline{47.8} & 28.1 & 14.1 & \underline{62.9}\sd{1.9} & \underline{83.5} & \textbf{69.6} & \underline{60.4} & 38.0 & \underline{43.5}\sd{0.8} & \underline{66.0} & \underline{61.9} & 31.5 & \underline{14.6} \\
        SUNet (R50, IN) & 33.4\sd{1.6} & 50.2 & 42.4 & 24.6 & \underline{16.4} & 57.2\sd{0.5} & \underline{74.1} & 58.5 & \underline{51.5} & \textbf{44.7} & 41.7\sd{0.8} & \underline{65.5} & 59.1 & 28.4 & \underline{14.0} \\
        SUNet (ViT-L, IN) & 34.8\sd{1.0} & 58.6 & 40.2 & 28.2 & 12.2 & 45.5\sd{1.6} & \underline{78.3} & 41.6 & 38.7 & 23.5 & 41.1\sd{0.3} & \underline{63.8} & 54.8 & 31.1 & \underline{14.5} \\
        SUNet (Swin-T, IN) & 32.8\sd{1.3} & 52.1 & 41.8 & 21.9 & 15.4 & 57.8\sd{1.4} & \underline{77.9} & 58.4 & \underline{53.1} & 41.6 & 41.7\sd{0.3} & \underline{64.6} & 59.6 & 28.7 & \underline{13.7} \\
        \midrule
        SUNet (R50, FLAIR)$^\delta$ & 36.4\sd{1.7} & 53.0 & 45.7 & 30.2 & \underline{16.6} & 55.8\sd{0.8} & \underline{75.2} & 57.4 & 46.8 & \underline{43.8} & 41.8\sd{0.4} & \underline{64.1} & 60.2 & 29.2 & \underline{13.5} \\
        SUNet (ViT-L, RETFound) & 33.9\sd{1.3} & 55.7 & 38.9 & 27.5 & 13.6 & 51.3\sd{0.7} & \underline{78.0} & 48.6 & 46.6 & 31.9 & 40.2\sd{0.2} & 61.9 & 57.2 & 29.2 & \underline{12.6} \\
        SUNet (ViT-B, MedSAM) & \underline{41.9}\sd{1.1} & 56.3 & \textbf{53.6} & \underline{42.5} & 15.3 & 54.3\sd{0.6} & \underline{75.9} & 56.4 & 51.9 & 33.0 & \underline{43.9}\sd{0.1} & \underline{64.4} & \underline{61.3} & \underline{36.7} & \underline{13.3} \\
        SUNet (Swin-B, RetSAM)$^\S$ & 36.4\sd{0.5} & 54.6 & 44.9 & 31.1 & 14.8 & 54.5\sd{2.5} & \underline{75.6} & 54.0 & \underline{48.0} & 40.4 & 41.4\sd{0.6} & \underline{64.7} & 58.5 & 31.0 & \underline{11.2} \\
        RetSAM (Swin-B, own dec.)$^\S$ & \underline{42.2}\sd{0.6} & 60.3 & \underline{48.9} & \underline{43.0} & \underline{16.5} & \underline{59.6}\sd{0.7} & \underline{82.2} & 61.6 & \underline{53.8} & 40.9 & 42.7\sd{0.2} & \underline{65.1} & 60.6 & \underline{34.5} & \underline{10.7} \\
        \bottomrule
    \end{tabular}}
\end{table}
        No model was best on all three datasets (Tab.\,\ref{tab:indomain}). nnU-Net had the highest mAUPR on DDR ($44.6\pm0.1$) and FGADR ($45.0\pm0.3$), and SegFormer on IDRiD ($65.8\pm0.7$), where nnU-Net ranked eighth ($59.1\pm1.1$). Several models were not significantly different from the best: SegFormer, MedSAM and RetSAM with its own decoder on DDR; SegFormer, UPerNet, MedSAM and the four ResNet-50 CNNs on FGADR; and UPerNet, U-Net++, nnU-Net and RetSAM with its own decoder on IDRiD. nnU-Net and SegFormer were the only models in this top group on all three datasets; FLAIR and RETFound, used with the SUNet decoder, were in it on none. RetSAM's DDR result may be inflated, because its pretraining included pseudo-labelled DDR test images (\S). How much the choice of model mattered depended on the dataset: mAUPR spanned 18.3 points on DDR and 20.3 on IDRiD, but only 4.8 on FGADR.

        Within the matched pairs, retinal pretraining gave no consistent gain. Relative to ImageNet initialisation of the same encoder, FLAIR changed mAUPR by $+3.0$, $-1.4$ and $+0.1$ points on DDR, IDRiD and FGADR, and RETFound by $-0.9$ on DDR and $+5.8$ on IDRiD. The one large gain occurred on IDRiD, the smallest training set (43 images), where the ImageNet ViT-L was the weakest model (45.5); even so, neither member of this pair reached the top group. Changing the decoder had effects of similar size: with the same encoder and weights, the UPerNet head outperformed the SUNet decoder by 4.1, 5.1 and 1.8 points (Swin-T), and RetSAM's own decoder outperformed it by 5.8, 5.1 and 1.3 points.

        Microaneurysms were the hardest lesion on every dataset, with a best MA AUPR of 18.6 on DDR, 44.7 on IDRiD and 16.7 on FGADR. On FGADR, no model was significantly below the best on this lesion, whereas on DDR and IDRiD 8 and 11 of the 14 other models were. Per-lesion standard deviations, 95\% confidence intervals and Dice are given in Appendix~\ref{app:in-domain}.

    \subsection{Freezing the encoder does not help and costs MedSAM and FLAIR most}
        \label{sec:fm-eval}        
        Full fine-tuning was at least as good as freezing the encoder in all 12 encoder--dataset comparisons of mAUPR (11 higher, one tie: RETFound on DDR, 33.9; Tab.\,\ref{tab:fm-results}) and significantly better in six. The cost was significant on all three datasets for MedSAM (3.2--5.5 points), on IDRiD and FGADR for FLAIR (4.0 and 2.5), on FGADR only for RetSAM (1.8) and on none for RETFound (0.0--0.8). Per lesion, the frozen encoder was significantly worse in 7 of 12 comparisons for MedSAM, 4 for FLAIR, 2 for RetSAM and none for RETFound, and never significantly better (App.\,\ref{app:fm-finetuning}).

        Microaneurysms were most affected. On FGADR, freezing lowered MA AUPR by 2.2 to 6.2 points for all four encoders, significantly for FLAIR, MedSAM and RetSAM; the frozen MedSAM was also unstable on IDRiD (MA: $24.9 \pm 12.1$). The best frozen encoder remained 8.2, 11.7 and 4.3 points below the best model  on DDR, IDRiD and FGADR (Sec.\,\ref{sec:in-domain-results}).
        \begin{table}[t]
    \centering
    \tabfont
    \setlength{\tabcolsep}{\tabsep}
    \caption{In-domain AUPR (\%) of the foundation-model encoders with the SUNet decoder, fine-tuned (Full) or frozen (Dec.: decoder only). Mean $\pm$ SD over three seeds. \textbf{Bold:} better of each pair; \underline{underlined:} not significantly different from it (Holm-adjusted $p \ge 0.05$). Other lesions in App.\,\ref{app:fm-finetuning}.}
    \label{tab:fm-results}
    \begin{tabular}{ll cccccc}
        \toprule
         & & \multicolumn{2}{c}{DDR} & \multicolumn{2}{c}{IDRiD} & \multicolumn{2}{c}{FGADR} \\
        \cmidrule(lr){3-4}\cmidrule(lr){5-6}\cmidrule(lr){7-8}
        Model & Enc. & mAUPR & MA & mAUPR & MA & mAUPR & MA \\
        \midrule
        SUNet (R50, FLAIR) & Full & \textbf{36.4}\sd{1.7} & \textbf{16.6}\sd{0.4} & \textbf{55.8}\sd{0.8} & \textbf{43.8}\sd{1.3} & \textbf{41.8}\sd{0.4} & \textbf{13.5}\sd{0.5} \\
         & Dec. & \underline{34.3}\sd{0.6} & \underline{15.8}\sd{0.2} & 51.8\sd{1.1} & \underline{41.8}\sd{0.6} & 39.3\sd{0.8} & 7.9\sd{2.9} \\
        \midrule
        SUNet (ViT-L, RETFound) & Full & \textbf{33.9}\sd{1.3} & \underline{13.6}\sd{0.6} & \textbf{51.3}\sd{0.7} & \textbf{31.9}\sd{2.5} & \textbf{40.2}\sd{0.2} & \textbf{12.6}\sd{0.4} \\
         & Dec. & \textbf{33.9}\sd{0.1} & \textbf{13.8}\sd{0.9} & \underline{50.5}\sd{0.8} & \textbf{31.9}\sd{3.1} & \underline{39.4}\sd{0.6} & \underline{10.4}\sd{2.7} \\
        \midrule
        SUNet (ViT-B, MedSAM) & Full & \textbf{41.9}\sd{1.1} & \textbf{15.3}\sd{0.1} & \textbf{54.3}\sd{0.6} & \textbf{33.0}\sd{1.0} & \textbf{43.9}\sd{0.1} & \textbf{13.3}\sd{0.8} \\
         & Dec. & 36.4\sd{0.8} & 13.7\sd{0.5} & 49.1\sd{3.9} & \underline{24.9}\sd{12.1} & 40.7\sd{0.1} & 7.1\sd{1.5} \\
        \midrule
        SUNet (Swin-B, RetSAM) & Full & \textbf{36.4}\sd{0.5} & \textbf{14.8}\sd{0.4} & \textbf{54.5}\sd{2.5} & \textbf{40.4}\sd{1.5} & \textbf{41.4}\sd{0.6} & \textbf{11.2}\sd{0.9} \\
         & Dec. & \underline{36.0}\sd{1.0} & \underline{13.8}\sd{0.3} & \underline{54.1}\sd{0.5} & \underline{40.0}\sd{1.7} & 39.6\sd{0.3} & 7.4\sd{0.8} \\
        \bottomrule
    \end{tabular}
\end{table}

    \subsection{nnU-Net is never significantly outperformed in external evaluation}
        \label{sec:external-eval}
        nnU-Net had the highest external mAUPR in seven of the nine train--test pairs and was not significantly different from the best in the other two (mean rank 1.2; Tab.~\ref{tab:external-results}). It was significantly ahead of all other models only after FGADR training, on MAPLES-DR (37.7 vs.\ 29.9) and e-ophtha (40.3 vs.\ 33.7); in the other five pairs it led by 0.2--0.8 points, with 3 to 12 models not significantly different. MedSAM had the highest mean on DIARETDB1 after DDR (30.1 vs.\ 29.7) and FGADR training (37.7 vs.\ 32.7), but not significantly above nnU-Net, which no model significantly outperformed.

        RetSAM with its own decoder had the second-best mean rank (3.4) and was in the top group in six of the nine pairs, as was SegFormer (6.0); MedSAM (4.6) was in four and RETFound (6.7) in one. RetSAM's results on MAPLES-DR and DIARETDB1 may be inflated by pretraining overlap (\S); on e-ophtha, outside its documented training data, it was in the top group after IDRiD and DDR training and third after FGADR training.

        In-domain rank predicted external rank only for some training sets. Across the 15 models, the Spearman correlation between in-domain and external mAUPR was 0.92, 0.75 and 0.88 (MAPLES-DR, e-ophtha, DIARETDB1) after DDR training, 0.70, 0.28 and 0.62 after IDRiD and 0.05, $-0.05$ and $-0.01$ after FGADR. On FGADR, in-domain mAUPR spanned only 4.8 points, with eight models in the top group, whereas external mAUPR spanned 15.2 to 21.8 points. nnU-Net, eighth in-domain on IDRiD, ranked first on all three external sets after IDRiD training. The training set also mattered: median mAUPR across models was higher after DDR (32.5, 45.3, 25.2) than after IDRiD (28.1, 39.3, 12.8) on all test sets, and than after FGADR (24.6, 27.2, 25.2) on MAPLES-DR and e-ophtha.

        In matched pairs, RETFound outperformed its ImageNet counterpart on MAPLES-DR and e-ophtha after every training set ($+2.2$ to $+6.9$ points) but not on DIARETDB1 ($-0.4$ to $-2.6$); FLAIR differed by $-0.8$ to $+4.3$ points, on test sets that overlap its pretraining data (Sec.~\ref{sec:discussion}).
        Microaneurysms transferred worst. After FGADR training, nnU-Net reached 15.3 MA AUPR on MAPLES-DR and 13.0 on e-ophtha, significantly above all other models (at most 7.6 and 6.6; App.~\ref{app:external-eval}). On DIARETDB1, no model exceeded 6.0 MA AUPR. 
         


\begin{table}[t]
    \centering
    \tabfont
    \setlength{\tabcolsep}{\tabsep}
    \caption{External mAUPR (\%) on MAPLES-DR (M), e-ophtha (E; EX and MA only) and DIARETDB1 (D). Mean $\pm$ SD over three seeds. Bold: best per column; underlined: not significantly different from the best (Holm-adjusted $p \geq 0.05$). Rank: mean rank over the nine train--test pairs (unrounded means). \S: test images or their source in RetSAM's pretraining data.
    }
    \label{tab:external-results}
    \fitwidth{%
    \begin{tabular}{l *{9}{c} c}
        \toprule
         & \multicolumn{3}{c}{Trained on IDRiD} & \multicolumn{3}{c}{Trained on DDR} & \multicolumn{3}{c}{Trained on FGADR} & \\
        \cmidrule(lr){2-4}\cmidrule(lr){5-7}\cmidrule(lr){8-10}
        Method & M$^\S$ & E & D$^\S$ & M$^\S$ & E & D$^\S$ & M$^\S$ & E & D$^\S$ & Rank \\
        \midrule
        U-Net (R50) & \underline{28.8}\sd{1.2} & 37.9\sd{1.4} & 11.2\sd{0.7} & 26.6\sd{5.1} & \underline{45.7}\sd{1.9} & 19.9\sd{3.2} & 22.5\sd{2.5} & 21.8\sd{7.2} & 24.2\sd{6.5} & 11.8 \\
        U-Net++ (R50) & \underline{27.9}\sd{0.3} & 38.2\sd{1.4} & 12.1\sd{2.0} & 25.9\sd{1.5} & \underline{44.6}\sd{2.6} & 20.8\sd{1.5} & 23.3\sd{2.3} & 24.9\sd{1.5} & 20.7\sd{3.7} & 11.7 \\
        DeepLabV3+ (R50) & \underline{33.7}\sd{0.3} & \underline{43.3}\sd{2.4} & \underline{17.6}\sd{1.6} & 27.0\sd{3.1} & 41.5\sd{0.9} & 17.7\sd{2.4} & 23.6\sd{1.7} & 22.8\sd{2.9} & 22.1\sd{3.6} & 9.7 \\
        FPN (R50) & \underline{33.2}\sd{1.0} & 42.2\sd{1.9} & \underline{16.6}\sd{1.6} & \underline{30.8}\sd{1.2} & 35.2\sd{5.9} & \underline{24.3}\sd{2.5} & 23.4\sd{3.6} & 26.3\sd{1.9} & 25.2\sd{5.4} & 8.8 \\
        nnU-Net (2D) & \textbf{34.2}\sd{0.5} & \textbf{46.2}\sd{0.5} & \textbf{20.2}\sd{1.7} & \textbf{38.8}\sd{1.1} & \textbf{47.9}\sd{1.4} & \underline{29.7}\sd{0.6} & \textbf{37.7}\sd{0.9} & \textbf{40.3}\sd{0.7} & \underline{32.7}\sd{0.5} & \textbf{1.2} \\
        \midrule
        SegFormer & \underline{32.1}\sd{1.1} & \underline{43.1}\sd{2.7} & \underline{19.6}\sd{4.7} & \underline{36.1}\sd{1.8} & \underline{46.2}\sd{1.1} & \underline{26.2}\sd{1.9} & 25.4\sd{1.9} & 27.2\sd{1.7} & 15.9\sd{3.7} & 6.0 \\
        UPerNet (Swin-T) & \underline{33.9}\sd{0.3} & 32.9\sd{2.5} & 13.6\sd{1.1} & \underline{33.0}\sd{3.5} & \underline{45.3}\sd{0.3} & \underline{25.7}\sd{2.5} & 25.5\sd{1.1} & 24.0\sd{1.4} & 21.2\sd{2.7} & 8.2 \\
        SUNet (R50, IN) & 25.5\sd{0.3} & 38.3\sd{0.5} & 10.7\sd{1.2} & 28.7\sd{1.5} & \underline{44.1}\sd{0.9} & 20.2\sd{1.8} & 24.5\sd{0.8} & 27.3\sd{1.7} & 25.8\sd{1.8} & 10.6 \\
        SUNet (ViT-L, IN) & 20.4\sd{1.2} & 32.5\sd{1.9} & 9.8\sd{0.3} & 32.1\sd{0.6} & \underline{44.8}\sd{0.4} & \underline{26.7}\sd{1.9} & 26.4\sd{2.8} & 28.2\sd{2.8} & \underline{30.8}\sd{1.1} & 9.2 \\
        SUNet (Swin-T, IN) & 26.8\sd{0.7} & 41.5\sd{0.6} & 12.8\sd{0.7} & 32.3\sd{1.2} & \underline{43.5}\sd{1.2} & 21.8\sd{2.7} & 23.7\sd{1.7} & 22.8\sd{1.7} & 24.8\sd{3.3} & 10.2 \\
        \midrule
        SUNet (R50, FLAIR) & 27.2\sd{0.5} & 37.5\sd{1.8} & 11.3\sd{0.7} & \underline{33.0}\sd{4.1} & \underline{46.0}\sd{2.0} & \underline{24.4}\sd{3.2} & 24.6\sd{3.2} & 28.4\sd{1.4} & \underline{28.6}\sd{3.4} & 8.1 \\
        SUNet (ViT-L, RETFound) & 27.3\sd{0.8} & 38.3\sd{3.0} & 9.4\sd{0.9} & 34.7\sd{0.6} & \underline{47.0}\sd{0.5} & 25.2\sd{1.6} & 29.9\sd{0.8} & 33.7\sd{1.0} & 28.2\sd{0.8} & 6.7 \\
        SUNet (ViT-B, MedSAM) & 28.1\sd{2.5} & 39.3\sd{1.7} & 14.1\sd{0.6} & \underline{38.0}\sd{1.0} & \underline{46.7}\sd{0.8} & \textbf{30.1}\sd{2.7} & 27.0\sd{0.5} & 27.2\sd{2.6} & \textbf{37.7}\sd{3.1} & 4.6 \\
        SUNet (Swin-B, RetSAM) & 26.2\sd{1.0} & 39.8\sd{1.3} & 11.5\sd{1.2} & 32.5\sd{1.0} & \underline{45.3}\sd{0.4} & \underline{27.1}\sd{2.1} & 24.0\sd{2.8} & 25.9\sd{2.2} & 18.7\sd{3.4} & 9.3 \\
        RetSAM (Swin-B, own dec.) & \underline{31.0}\sd{0.7} & \underline{46.0}\sd{1.9} & 16.4\sd{1.9} & \underline{34.8}\sd{1.0} & \underline{47.7}\sd{0.7} & \underline{27.5}\sd{0.8} & 28.9\sd{1.4} & 29.0\sd{1.1} & \underline{31.3}\sd{5.1} & 3.4 \\
        \bottomrule
        \end{tabular}}
\end{table}

    \subsection{Pooling the training sets improves external performance}
        \label{sec:pool}
\begin{figure}[t]
            \centering
            \includegraphics[width=1\linewidth]{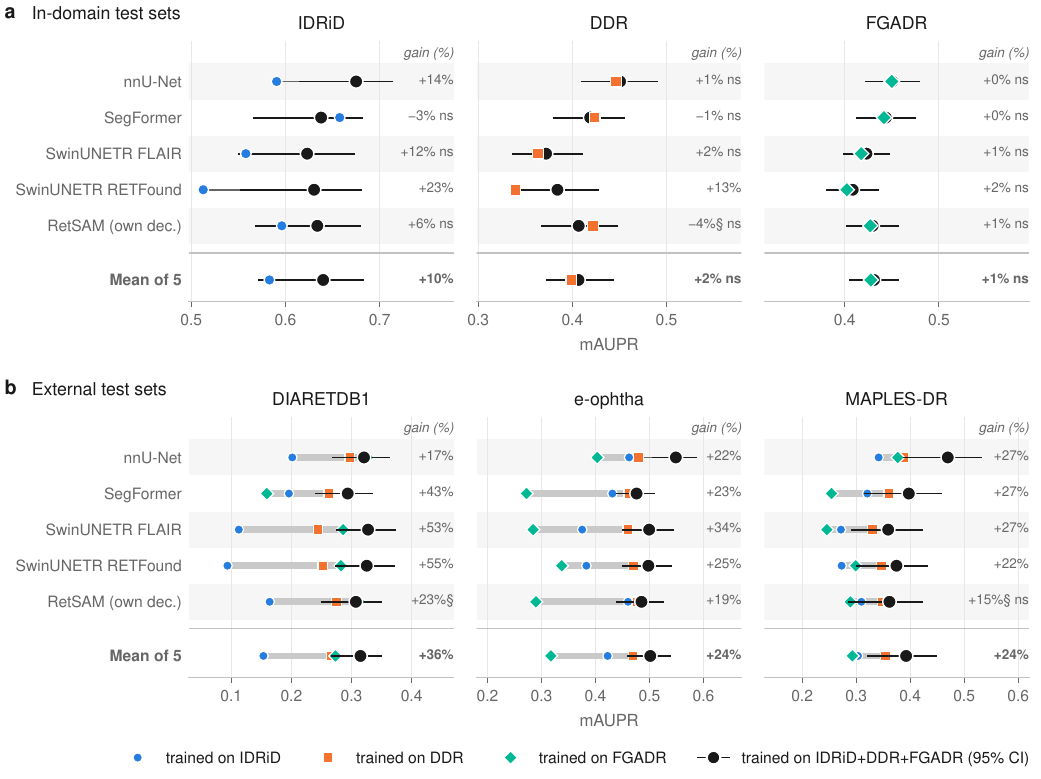}
            \vspace{-0.6cm}
            \caption{mAUPR ($\times 100$) on (a) in-domain and (b) external test sets after training on one dataset (coloured) or on pooled IDRiD, DDR and FGADR (black; 95\% CI). Gain: (a) relative to the model trained on that dataset; (b) relative to the mean of the three single-source models (App.\,\ref{app:pooled}: change relative to the best one). ns: not significant; \S: test images in RetSAM's pretraining data.} 
            \label{fig:pooled}
            \vspace{-0.5cm}
        \end{figure}

        We trained five models on the pooled training sets of IDRiD, DDR and FGADR (Fig.\,\ref{fig:pooled}). Externally, each pooled model was never significantly worse than the same model trained on the best single training set for that test set, and was higher in 13 of 15 model--test-set pairs, by 0.8 to 8.2 points, significantly in six (nnU-Net and RETFound on e-ophtha and MAPLES-DR, FLAIR on e-ophtha, SegFormer on MAPLES-DR). The exceptions were nnU-Net and RetSAM on DIARETDB1, where FGADR training gave 0.6 points more (not significant). Relative to the average single-source model, the gain was 15 to 55\% (Fig.\,\ref{fig:pooled}). Pooled nnU-Net reached 54.9 on e-ophtha and 47.0 on MAPLES-DR, higher than any single-source configuration (Sec.\,\ref{sec:external-eval}).
        
        In-domain, pooling mattered mainly for IDRiD, the smallest training set: mAUPR rose by 8.4 points for nnU-Net and 11.7 for RETFound (both significant), so that pooled nnU-Net (67.5) exceeded the best IDRiD-only model (SegFormer, 65.8); SegFormer itself changed by $-2.0$ points (not significant). On DDR, only RETFound gained significantly (+4.5); on FGADR, no change exceeded 0.6 points. Because the pooled set is larger than any single training set and, with a fixed number of epochs, also yields more optimisation steps, these gains combine more data, more diverse data and longer training.
        
    \subsection{Defocus degrades all models most and     average rankings are preserved}
        \label{sec:img-quality}
        \begin{figure}[t]
            \centering
            \includegraphics[width=1\linewidth]{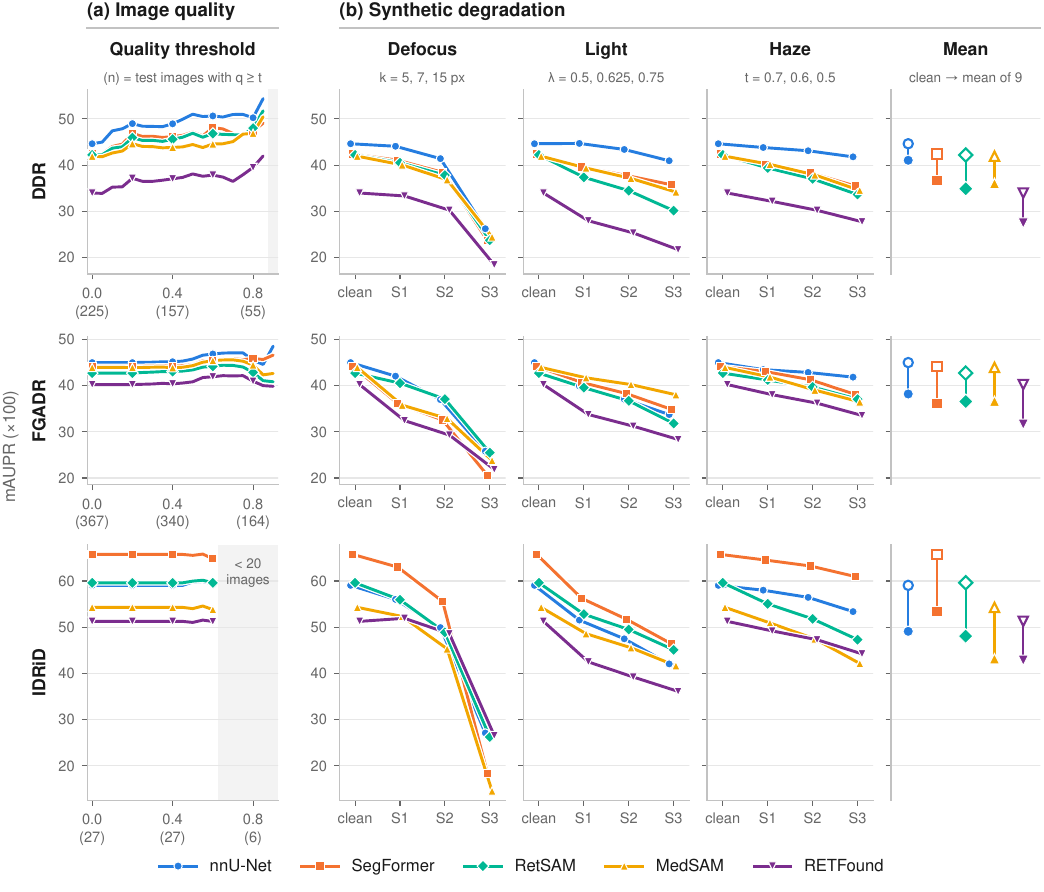}
            \vspace{-0.5cm}
            \caption{In-domain mAUPR ($\times 100$) of five models (mean of three seeds; RetSAM: own decoder). (a) Nested subsets of test images with predicted gradability $q \geq t$; parentheses: images kept; grey: fewer than 20 images. (b) Defocus (kernel $k$), uneven illumination ($\lambda$) and haze (transmission $t$) at three severities; right: clean (open) and mean of the nine degraded conditions (filled).
            }
            \label{fig:robustness}
            \vspace{-0.5cm}
        \end{figure}

        \paragraph{Image quality.} Restricting the DDR test set to images of higher predicted gradability raised mAUPR for all five models (Fig.\,\ref{fig:robustness}a), from 44.6 to about 50 for nnU-Net at $t = 0.8$ (55 images), and nnU-Net remained first at every threshold. On FGADR, the curves were flat up to $t\approx0.7$; at the highest thresholds RetSAM, MedSAM and RETFound declined slightly. All 27 IDRiD test images had $q\geq0.4$, so IDRiD provides no quality strata. Because the subsets are nested and lesion prevalence changes with $t$, these curves describe the retained images rather than an effect of quality alone.

        \paragraph{Synthetic degradation.} Strong defocus (15-pixel kernel) caused the largest drop for every model on every dataset, and haze the smallest (Fig.\,\ref{fig:robustness}b). The largest single drop was SegFormer's on IDRiD, from 65.8 to ${\approx}18$ under strong defocus. No model was most robust everywhere: averaged over the nine degraded conditions, nnU-Net lost least on DDR and RETFound on IDRiD. The best clean model remained best on average under degradation on each dataset: nnU-Net on DDR and FGADR, and SegFormer on IDRiD.
    
\section{Discussion}
    \label{sec:discussion}
    Under a common protocol, foundation models pretrained on retinal or medical images did not outperform well-configured standard models, more labelled data helped more consistently than pretraining, and microaneurysm segmentation remained poor for every model.

    \paragraph{Well-configured standard models remain hard to beat.} nnU-Net was in the top group on all three in-domain datasets and in all nine external train--test pairs. All models received the same $1024\times1024$ input, so resolution does not explain this; nnU-Net's self-configured pipeline (augmentation, loss, a 250,000-iteration schedule and mirrored inference) is the likelier cause, as in 3D segmentation~\citep{isensee2024nnu}. The ResNet-50 CNNs under our common protocol had mean external ranks of 8.8 to 11.8, so the lead reflects the pipeline more than the use of a CNN; we did not ablate its components.

    \paragraph{Retinal pretraining gives no consistent in-domain gain but may improve transfer.} With encoder, decoder and training fixed, retinal pretraining changed in-domain mAUPR by $-1.4$ to $+5.8$ points. RETFound's gain on IDRiD, the smallest training set, may suggest that pretraining helps most when labels are scarce, but FLAIR lost points on the same dataset and the ImageNet ViT-L was the weakest model there. Externally, RETFound gained on MAPLES-DR and e-ophtha but not on DIARETDB1; that retinal pretraining improves transfer more than in-domain accuracy thus rests on one encoder pair, because FLAIR's external test sets overlap its pretraining data.

    \paragraph{Labelled data helped more consistently than pretraining.} Pooling the three training sets was never significantly worse than the best single source externally and was significantly better in 6 of 15 comparisons, and it lifted nnU-Net on IDRiD above every IDRiD-only model. This agrees with \citet{playout2024cross} for a single U-Net and extends it to foundation-model encoders. Data diversity, data size and more optimisation steps cannot be separated; that nnU-Net, whose schedule is fixed in iterations, also gained significantly on IDRiD suggests that longer training alone does not explain the effect.

    \paragraph{The decoder and fine-tuning regime matter as much as pretraining.} With fixed encoder weights, changing the decoder changed in-domain mAUPR by up to 5.8 points, as much as the largest pretraining effect, and RetSAM's own decoder beat SUNet in all twelve comparisons. The shared decoder may thus understate foundation-model encoders, yet RetSAM with its own decoder still did not beat the best standard model in-domain. Freezing significantly lowered mAUPR on three datasets for MedSAM, two for FLAIR and at most one for RetSAM and RETFound; as FLAIR is also pretrained on fundus images, pretraining domain alone does not explain this ordering.

    \paragraph{Pretraining overlap complicates external evaluation.} Public lesion datasets are part of the pretraining data of RetSAM and FLAIR (Sec.~\ref{sec:intro}), so an external test set may not be external for these models. On e-ophtha, outside RetSAM's documented data, RetSAM with its own decoder was still in the top group after IDRiD and DDR training, whereas FLAIR's external gains were all measured on overlapping test sets. Foundation-model releases should list their pretraining images so that benchmarks can exclude them.

    \paragraph{In-domain benchmarks can hide external differences.} In-domain rank predicted external rank after DDR training (Spearman $\rho = 0.75$--$0.92$) but not after FGADR training ($\rho \approx 0$): FGADR's narrow in-domain range (4.8 points, eight models tied) hid external differences of up to 21.8 points, and after FGADR training nnU-Net alone was in the top group on MAPLES-DR and e-ophtha. Benchmarks therefore need several training and test sets, and AUPR should be compared only within a test set, because its chance level equals lesion prevalence, which varies more than a hundredfold across lesions and datasets.

    \paragraph{Microaneurysm segmentation remains unsolved.} The best in-domain MA AUPR was 18.6 on DDR and 16.7 on FGADR, and MA AUPR on DIARETDB1 was at most 6.0. Part of this reflects label definitions (e-ophtha's microaneurysm class includes small haemorrhages, DIARETDB1 provides consensus regions, and ophthalmologists disagree on which lesions are present;~\citealp{lepetit2026retinal}), and part the metric: at $1024\times1024$ a microaneurysm spans a few pixels, so pixel-level AUPR penalises boundary offsets that lesion-level metrics would tolerate.

    \paragraph{Synthetic degradation preserved rankings that dataset shift changed.} The best clean model remained best on average under degradation, but SegFormer, best on IDRiD clean and degraded, was outperformed on all three external test sets by nnU-Net, eighth in-domain, after IDRiD training. Generic corruptions do not reproduce shifts in cameras, populations and annotation conventions and cannot replace external evaluation.      

    \subsection{Clinical implications}
        Whether pixel-level masks add clinical value beyond image-level grades and coarse localisation is unresolved~\citep{dey2026managing}; our results set conditions for any such use. Microaneurysm masks are not yet reliable enough for grading or follow-up. Operating points transferred poorly: trained on IDRiD, U-Net++ reached 31.3 AUPR for microaneurysms on e-ophtha but 1.4 Dice at the threshold chosen on IDRiD, so thresholds should be recalibrated on target-site data. Image focus should be checked before masks are used. A model trained on a single annotated source, as is common in low-resource settings, should be validated on local data, and pooling the available public lesion datasets is a simple way to improve transfer. For validation practice, we recommend reporting external results, auditing pretraining overlap and comparing against a well-configured nnU-Net.

    \subsection{Limitations and future directions}
        All models except nnU-Net shared one protocol (learning rate $3\times10^{-4}$, 100 epochs, no layer-wise decay), which may under-tune large pretrained encoders; our conclusions hold for this protocol, and nnU-Net used its own pipeline with a far longer schedule (250,000 iterations) and test-time mirroring. Three observations suggest that the protocol did not erase useful pretrained features: freezing never improved mAUPR, RETFound transferred better than its ImageNet counterpart, and MedSAM reached the in-domain top group on DDR and FGADR. Only two foundation models had a matched counterpart (SAM ViT-B for MedSAM and ImageNet Swin-B for RetSAM were not trained), frozen encoders lacked generic controls, and the pooled experiment used five models and does not separate data diversity from size. Evaluation was pixel-level, DIARETDB1's reference is approximate, FGADR was split without patient grouping, robustness was tested with three degradations in-domain, and all external test sets are European. Future work should add lesion-level and multi-reader evaluation, segmentation-specific adaptation of foundation models, non-European test sets and public release of trained models with documented pretraining.

\section{Conclusion}
    \label{sec:conclusion}
    Under a common protocol, foundation models pretrained on retinal or medical images did not outperform well-configured standard models for DR lesion segmentation, retinal pretraining gave no consistent gain over ImageNet initialisation, and pooling labelled datasets improved external performance more consistently than pretraining. Rankings depended on the training and test sets, microaneurysm segmentation remained poor for every model, and public lesion datasets already overlap with foundation-model pretraining data. Progress will require larger, consistently annotated lesion datasets, lesion-level evaluation on several external datasets and segmentation-specific adaptation of foundation models; our splits, weights and code are released to support this.
    
\clearpage  
\midlacknowledgments{
    This project was funded by the Deutsche Forschungsgemeinschaft (DFG, German Research Foundation) under Germany's Excellence Strategy – EXC number 2064/2 in cooperation with the African Institute for Mathematical Sciences.
    Jeremiah Fadugba is funded by the Windfall Foundation and by a New Frontiers Research Award from the Oppenheimer Memorial Trust.   
    
}

\bibliography{midl-biblio}
\newpage

\appendix
\section{Dice}
    \label{app:dice}
    Dice is computed for each lesion class $c$ from counts pooled over all test pixels,
    \begin{equation}
      \mathrm{Dice}_c = \frac{2\,TP_c(\tau_c)}{2\,TP_c(\tau_c) + FP_c(\tau_c) + FN_c(\tau_c)},
    \end{equation}
    at a threshold $\tau_c$ that maximises Dice on the source validation split and is then fixed for all test sets.
        
    \section{In-domain results}
        \label{app:in-domain}
        Tables\,\ref{tab:results-final-ddr-ci}--\ref{tab:results-final-idrid-ci} report AUPR and Dice (\%) on each in-domain test set: mean $\pm$ SD over three seeds, with the percentile 95\% bootstrap CI below (Sec.~\ref{sec:stats}). Bold: best per column; underlined: not significantly different from the best (two-sided paired bootstrap, Holm-adjusted $p \geq 0.05$). \S: RetSAM was pretrained with pseudo-labels on all DDR images, including the test set.
        \begin{table}[H]
\centering
\caption{In-domain lesion segmentation on the DDR test set (225 images)}
\label{tab:results-final-ddr-ci}
\small
\resizebox{\ifdim\width>\linewidth\linewidth\else\width\fi}{!}{%
}
\end{table}
        \begin{table}[H]
\centering
\caption{In-domain lesion segmentation on the FGADR test set (367 images)}
\label{tab:results-final-fgadr-ci}
\small
\resizebox{\ifdim\width>\linewidth\linewidth\else\width\fi}{!}{%
%
}
\end{table}
        \begin{table}[H]
\centering
\caption{In-domain lesion segmentation on the IDRiD test set (27 images)}
\label{tab:results-final-idrid-ci}
\small
\resizebox{\ifdim\width>\linewidth\linewidth\else\width\fi}{!}{%
%
 \\
\bottomrule
\end{tabular}}
\end{table}

    \section{Fine-tuned vs.\ frozen encoders}
        \label{app:fm-finetuning}
        Tables~\ref{tab:results-final-finetuning-ddr-ci}--\ref{tab:results-final-finetuning-fgadr-ci} compare full fine-tuning with a frozen encoder (decoder only trained) for the four foundation-model encoders with the SUNet decoder, in-domain on each dataset. Entries are mean $\pm$ SD over three seeds with the 95\% CI below. Bold: better mean of each pair; underlined: not significantly different from it (Holm-adjusted $p \geq 0.05$). \S: test images in RetSAM's pretraining data.
        \begin{table}[!htbp]
\centering
\caption{In-domain lesion segmentation on the DDR test set (225 images) of foundation-model encoders fine-tuned (Full) or frozen (Dec.: decoder only trained). Mean$\pm$std over 3 seeds, with confidence interval below. Bold: better mean of each Full/Dec. pair; underlined: not significantly different from it. $^\S$RetSAM was pretrained on all DDR images, including the test set.}
\label{tab:results-final-finetuning-ddr-ci}
\small
\resizebox{\ifdim\width>\linewidth\linewidth\else\width\fi}{!}{%
}
\end{table}
        \begin{table}[H]
\centering
\caption{In-domain lesion segmentation on the IDRiD test set (27 images) of foundation-model encoders fine-tuned (Full) or frozen (Dec.: decoder only trained). Mean$\pm$std over 3 seeds, with confidence interval below. Bold: better mean of each Full/Dec. pair; underlined: not significantly different from it.}
\label{tab:results-final-finetuning-idrid-ci}
\small
\resizebox{\ifdim\width>\linewidth\linewidth\else\width\fi}{!}{%
%
}
\end{table}
        \begin{table}[H]
\centering
\caption{In-domain lesion segmentation on the FGADR test set (367 images) of foundation-model encoders fine-tuned (Full) or frozen (Dec.: decoder only trained). Mean$\pm$std over 3 seeds, with confidence interval below. Bold: better mean of each Full/Dec. pair; underlined: not significantly different from it.}
\label{tab:results-final-finetuning-fgadr-ci}
\small
\resizebox{\ifdim\width>\linewidth\linewidth\else\width\fi}{!}{%
%
 \\
\bottomrule
\end{tabular}}
\end{table}

    \section{External evaluation}
        \label{app:external-eval}
        Tables~\ref{tab:results-final-ood-diaretdb1-ci}--\ref{tab:results-final-ood-eophtha-ci} report out-Tables~13--15 report AUPR and Dice (\%) on the external test sets for models trained on IDRiD, DDR or FGADR: mean $\pm$ SD over three seeds, with the 95\% CI below. Bold: best per column and training set; underlined: not significantly different from it (two-sided paired bootstrap, Holm-adjusted $p \geq 0.05$). \S: test images or their source in RetSAM's pretraining data, so its results may be inflated.
        
\begin{table}[H]
\centering
\caption{External evaluation on DIARETDB1 (61 images): AUPR and Dice (\%), mean $\pm$ SD over three seeds, 95\% CI below. Bold: best per column and training set; underlined: not significantly different from it (two-sided paired bootstrap, Holm-adjusted $p \geq 0.05$). \S: see Table~\ref{tab:external-results}.}
\label{tab:results-final-ood-diaretdb1-ci}
\tabfont
\fitpage{%
\begin{tabular}{ll *{10}{c}}
\toprule
 &  & \multicolumn{5}{c}{AUPR} & \multicolumn{5}{c}{Dice} \\
\cmidrule(lr){3-7}\cmidrule(lr){8-12}
 & Model & mAUPR & EX & HE & SE & MA & mDice & EX & HE & SE & MA \\
\midrule
\multirow{30}{*}{\rotatebox[origin=c]{90}{IDRiD}} & U-Net (R50) & \mcell{11.2}{0.7}{7.9}{14.2} & \mcell{19.4}{0.3}{13.2}{25.0} & \mcell{11.4}{1.8}{7.9}{16.7} & \mcell{\underline{10.5}}{3.6}{1.8}{18.5} & \mcell{\underline{3.6}}{0.1}{1.9}{5.7} & \mcell{11.2}{1.7}{7.4}{14.6} & \mcell{23.3}{3.5}{15.8}{28.4} & \mcell{8.5}{5.9}{3.1}{16.1} & \mcell{\underline{10.0}}{5.8}{2.1}{19.8} & \mcell{2.9}{1.8}{1.0}{6.0} \\
 & U-Net++ (R50) & \mcell{12.1}{2.0}{8.3}{15.7} & \mcell{18.9}{3.0}{12.8}{25.8} & \mcell{12.9}{2.2}{8.8}{18.9} & \mcell{\underline{13.3}}{3.3}{2.3}{21.8} & \mcell{\underline{3.4}}{0.5}{1.8}{5.4} & \mcell{9.9}{3.8}{5.6}{15.2} & \mcell{20.6}{4.0}{12.5}{27.4} & \mcell{12.2}{7.4}{5.0}{21.9} & \mcell{\underline{5.3}}{3.5}{1.1}{11.7} & \mcell{1.4}{0.7}{0.6}{4.1} \\
 & DeepLabV3+ (R50) & \mcell{\underline{17.6}}{1.6}{13.4}{22.0} & \mcell{\underline{35.3}}{5.2}{24.8}{44.1} & \mcell{14.5}{3.7}{9.0}{23.3} & \mcell{\underline{16.3}}{2.1}{5.1}{26.6} & \mcell{\underline{4.4}}{0.4}{2.3}{6.9} & \mcell{18.3}{2.7}{13.5}{22.5} & \mcell{\underline{28.9}}{0.2}{23.9}{32.7} & \mcell{12.8}{7.6}{4.9}{25.4} & \mcell{\underline{24.2}}{6.5}{9.2}{35.7} & \mcell{7.3}{0.6}{4.4}{10.1} \\
 & FPN (R50) & \mcell{\underline{16.6}}{1.6}{11.6}{21.8} & \mcell{\underline{30.7}}{5.3}{20.0}{40.2} & \mcell{14.6}{5.9}{8.5}{23.3} & \mcell{\textbf{17.2}}{2.2}{4.3}{29.6} & \mcell{\underline{3.8}}{0.3}{2.1}{5.5} & \mcell{\underline{19.5}}{3.1}{13.9}{23.7} & \mcell{\underline{29.3}}{0.5}{24.1}{33.4} & \mcell{13.1}{8.9}{5.1}{23.8} & \mcell{\textbf{28.7}}{4.6}{11.4}{38.9} & \mcell{6.9}{0.7}{4.2}{9.5} \\
 & nnU-Net (2D) & \mcell{\textbf{20.2}}{1.7}{16.1}{24.0} & \mcell{\textbf{38.7}}{3.8}{27.9}{46.8} & \mcell{\underline{27.8}}{4.1}{20.4}{35.1} & \mcell{\underline{9.5}}{1.4}{2.0}{19.4} & \mcell{\textbf{4.6}}{0.3}{2.5}{6.7} & \mcell{\textbf{25.7}}{0.7}{20.2}{29.4} & \mcell{\textbf{29.4}}{0.5}{25.2}{33.2} & \mcell{\underline{36.7}}{4.2}{29.0}{44.1} & \mcell{\underline{26.9}}{1.9}{7.4}{40.9} & \mcell{\textbf{9.8}}{0.3}{6.1}{12.9} \\
\cmidrule(l){2-12}
 & SegFormer & \mcell{\underline{19.6}}{4.7}{14.2}{25.8} & \mcell{25.3}{4.4}{16.3}{33.3} & \mcell{\textbf{33.9}}{6.4}{24.2}{45.2} & \mcell{\underline{14.7}}{7.2}{2.8}{28.0} & \mcell{\underline{4.4}}{0.9}{2.5}{6.8} & \mcell{\underline{19.4}}{7.2}{11.6}{27.3} & \mcell{\underline{24.5}}{3.8}{16.1}{30.1} & \mcell{\underline{34.8}}{6.3}{24.1}{45.5} & \mcell{\underline{14.7}}{15.0}{2.3}{30.0} & \mcell{3.6}{3.9}{0.7}{8.3} \\
 & UPerNet (Swin-T) & \mcell{13.6}{1.1}{9.7}{18.5} & \mcell{18.2}{0.6}{11.1}{27.3} & \mcell{21.2}{3.1}{14.7}{30.9} & \mcell{\underline{11.8}}{1.8}{1.5}{18.7} & \mcell{\underline{3.1}}{0.3}{1.6}{5.0} & \mcell{13.4}{1.0}{9.1}{18.4} & \mcell{21.9}{1.0}{13.9}{27.8} & \mcell{25.0}{2.7}{16.1}{35.2} & \mcell{\underline{5.1}}{0.6}{1.1}{10.2} & \mcell{1.4}{0.3}{0.6}{3.8} \\
 & SUNet (R50, IN) & \mcell{10.7}{1.2}{8.2}{13.4} & \mcell{14.4}{0.6}{10.0}{18.5} & \mcell{19.4}{3.7}{13.2}{26.4} & \mcell{\underline{5.6}}{0.5}{1.0}{11.3} & \mcell{\underline{3.3}}{0.5}{1.8}{5.2} & \mcell{15.1}{1.9}{11.0}{18.9} & \mcell{22.2}{0.7}{14.9}{27.3} & \mcell{27.7}{4.8}{19.4}{35.8} & \mcell{\underline{6.7}}{1.6}{1.6}{11.4} & \mcell{4.1}{2.8}{1.4}{7.7} \\
 & SUNet (ViT-L, IN) & \mcell{9.8}{0.3}{7.0}{12.5} & \mcell{19.1}{1.8}{13.5}{24.6} & \mcell{10.9}{1.2}{5.8}{17.1} & \mcell{\underline{7.2}}{1.5}{1.1}{13.8} & \mcell{\underline{1.9}}{0.3}{0.9}{3.4} & \mcell{15.3}{0.5}{11.7}{18.1} & \mcell{\underline{26.8}}{0.9}{20.7}{30.8} & \mcell{19.4}{2.4}{11.8}{26.6} & \mcell{\underline{10.5}}{0.8}{3.0}{15.1} & \mcell{4.5}{0.6}{2.5}{6.5} \\
 & SUNet (Swin-T, IN) & \mcell{12.8}{0.7}{10.1}{15.4} & \mcell{17.2}{1.4}{12.3}{21.7} & \mcell{22.1}{1.2}{16.4}{28.6} & \mcell{\underline{8.7}}{0.6}{2.2}{15.3} & \mcell{\underline{3.2}}{0.0}{1.9}{4.8} & \mcell{20.1}{1.1}{16.6}{22.8} & \mcell{\underline{27.7}}{1.5}{21.6}{31.7} & \mcell{\underline{32.9}}{1.4}{25.3}{40.7} & \mcell{\underline{13.5}}{3.4}{4.5}{19.3} & \mcell{6.4}{1.4}{3.6}{9.6} \\
\cmidrule(l){2-12}
 & SUNet (R50, FLAIR) & \mcell{11.3}{0.7}{8.6}{13.9} & \mcell{15.0}{1.2}{10.7}{19.1} & \mcell{18.7}{1.0}{13.7}{24.3} & \mcell{\underline{8.3}}{0.4}{1.4}{15.5} & \mcell{\underline{3.0}}{0.5}{1.7}{4.7} & \mcell{16.9}{2.6}{12.2}{20.6} & \mcell{\underline{24.2}}{3.0}{16.8}{29.4} & \mcell{29.1}{2.0}{22.0}{35.7} & \mcell{\underline{9.5}}{3.8}{2.4}{16.2} & \mcell{4.8}{2.3}{2.1}{8.1} \\
 & SUNet (ViT-L, RETFound) & \mcell{9.4}{0.9}{6.7}{12.0} & \mcell{17.1}{0.7}{12.6}{21.2} & \mcell{10.4}{1.3}{6.2}{16.2} & \mcell{\underline{6.8}}{2.4}{0.9}{13.9} & \mcell{\underline{3.2}}{0.9}{1.6}{5.2} & \mcell{17.5}{2.3}{12.4}{21.3} & \mcell{25.4}{2.0}{20.2}{29.3} & \mcell{21.8}{1.5}{14.5}{28.7} & \mcell{\underline{16.9}}{5.5}{3.7}{28.1} & \mcell{5.8}{0.7}{3.2}{8.4} \\
 & SUNet (ViT-B, MedSAM) & \mcell{14.1}{0.6}{11.3}{17.1} & \mcell{18.0}{0.1}{13.4}{21.8} & \mcell{\underline{24.1}}{0.6}{18.9}{30.7} & \mcell{\underline{10.7}}{2.3}{2.8}{19.4} & \mcell{\underline{3.7}}{0.3}{2.1}{5.4} & \mcell{\underline{24.9}}{0.7}{20.1}{28.3} & \mcell{\underline{28.6}}{0.7}{24.3}{32.0} & \mcell{\textbf{38.3}}{1.2}{32.2}{45.7} & \mcell{\underline{25.7}}{3.5}{9.4}{36.0} & \mcell{7.0}{0.2}{4.1}{9.9} \\
 & SUNet (Swin-B, RetSAM)$^\S$ & \mcell{11.5}{1.2}{8.4}{14.6} & \mcell{17.1}{0.3}{12.0}{21.6} & \mcell{16.3}{2.5}{10.9}{22.7} & \mcell{\underline{9.3}}{2.9}{2.3}{17.3} & \mcell{\underline{3.4}}{0.1}{2.1}{5.0} & \mcell{18.8}{0.8}{15.0}{21.6} & \mcell{\underline{27.6}}{1.2}{21.9}{31.5} & \mcell{28.4}{3.8}{20.7}{35.7} & \mcell{\underline{13.3}}{1.5}{3.9}{18.8} & \mcell{5.8}{0.7}{3.4}{9.1} \\
 & RetSAM (Swin-B, own dec.)$^\S$ & \mcell{16.4}{1.9}{12.4}{19.8} & \mcell{23.1}{1.7}{17.3}{28.0} & \mcell{\underline{25.3}}{3.2}{17.1}{33.1} & \mcell{\underline{13.2}}{2.8}{3.3}{22.7} & \mcell{\underline{4.0}}{0.3}{2.2}{6.0} & \mcell{\underline{23.6}}{2.1}{19.4}{26.6} & \mcell{\underline{29.1}}{0.7}{25.0}{32.4} & \mcell{\underline{35.1}}{1.1}{28.4}{41.9} & \mcell{\underline{21.5}}{6.5}{7.5}{30.6} & \mcell{8.7}{0.2}{5.5}{11.4} \\
\midrule
\multirow{30}{*}{\rotatebox[origin=c]{90}{DDR}} & U-Net (R50) & \mcell{19.9}{3.2}{14.6}{24.7} & \mcell{43.8}{3.6}{32.3}{52.0} & \mcell{17.0}{7.2}{7.9}{27.9} & \mcell{\underline{14.9}}{3.6}{3.1}{27.4} & \mcell{4.0}{0.3}{1.9}{6.4} & \mcell{17.9}{2.2}{12.8}{21.5} & \mcell{20.0}{0.6}{14.8}{23.8} & \mcell{17.0}{5.9}{9.0}{25.3} & \mcell{23.7}{4.0}{8.0}{34.0} & \mcell{11.0}{0.4}{6.4}{15.1} \\
 & U-Net++ (R50) & \mcell{20.8}{1.5}{16.0}{24.3} & \mcell{\underline{51.8}}{5.6}{41.7}{58.8} & \mcell{10.0}{7.1}{4.1}{20.3} & \mcell{\underline{17.5}}{1.0}{3.9}{26.0} & \mcell{4.1}{0.1}{1.9}{6.5} & \mcell{16.8}{1.9}{11.4}{19.9} & \mcell{20.0}{0.6}{14.9}{23.8} & \mcell{8.5}{7.0}{2.5}{17.6} & \mcell{27.0}{1.5}{11.0}{34.0} & \mcell{\underline{11.6}}{0.3}{6.8}{15.7} \\
 & DeepLabV3+ (R50) & \mcell{17.7}{2.4}{14.3}{21.6} & \mcell{33.0}{0.9}{24.9}{40.0} & \mcell{23.3}{12.2}{10.7}{39.4} & \mcell{\underline{11.1}}{2.6}{1.9}{21.7} & \mcell{3.5}{0.2}{1.6}{5.6} & \mcell{16.1}{0.7}{12.3}{18.9} & \mcell{19.2}{1.1}{14.1}{22.9} & \mcell{15.1}{5.5}{7.9}{24.4} & \mcell{21.2}{3.3}{8.5}{28.2} & \mcell{9.1}{0.3}{5.0}{13.1} \\
 & FPN (R50) & \mcell{\underline{24.3}}{2.5}{19.5}{29.6} & \mcell{\underline{42.4}}{7.1}{30.6}{52.9} & \mcell{\underline{41.7}}{2.2}{30.8}{54.3} & \mcell{\underline{12.0}}{1.7}{1.5}{20.0} & \mcell{1.2}{1.4}{0.2}{3.1} & \mcell{17.7}{0.9}{13.2}{20.8} & \mcell{\underline{20.4}}{0.5}{14.7}{24.5} & \mcell{\underline{25.7}}{1.3}{17.2}{35.2} & \mcell{21.2}{0.3}{5.9}{28.4} & \mcell{3.4}{3.6}{0.6}{7.7} \\
 & nnU-Net (2D) & \mcell{\underline{29.7}}{0.6}{25.2}{33.2} & \mcell{\textbf{54.3}}{2.2}{45.5}{59.6} & \mcell{\underline{40.3}}{1.9}{32.9}{47.2} & \mcell{\underline{18.8}}{1.2}{6.6}{29.8} & \mcell{\underline{5.5}}{0.6}{3.4}{7.9} & \mcell{\underline{24.5}}{0.2}{20.2}{27.0} & \mcell{\underline{20.6}}{0.5}{16.8}{24.6} & \mcell{\textbf{31.4}}{0.6}{25.6}{38.8} & \mcell{\underline{34.9}}{1.1}{19.4}{41.9} & \mcell{\underline{11.1}}{0.3}{7.7}{13.6} \\
\cmidrule(l){2-12}
 & SegFormer & \mcell{\underline{26.2}}{1.9}{20.9}{30.0} & \mcell{33.1}{1.7}{24.2}{41.1} & \mcell{36.7}{1.7}{27.8}{46.1} & \mcell{\textbf{29.0}}{4.1}{13.4}{39.1} & \mcell{\textbf{6.0}}{1.1}{3.1}{9.4} & \mcell{\underline{24.9}}{1.1}{20.7}{27.5} & \mcell{\underline{20.7}}{0.3}{15.6}{24.2} & \mcell{\underline{29.9}}{0.7}{22.9}{38.8} & \mcell{\textbf{37.9}}{3.6}{24.4}{44.3} & \mcell{\underline{11.3}}{1.1}{6.6}{15.3} \\
 & UPerNet (Swin-T) & \mcell{\underline{25.7}}{2.5}{20.5}{29.7} & \mcell{38.8}{2.5}{27.4}{46.6} & \mcell{34.9}{5.6}{26.9}{44.1} & \mcell{\underline{24.6}}{6.8}{9.2}{39.6} & \mcell{\underline{4.7}}{0.4}{2.5}{7.0} & \mcell{\underline{22.8}}{3.1}{17.5}{26.6} & \mcell{\underline{21.1}}{0.5}{16.2}{25.0} & \mcell{\underline{28.8}}{4.1}{21.3}{37.6} & \mcell{\underline{30.3}}{8.3}{14.0}{40.2} & \mcell{\underline{10.9}}{0.6}{6.6}{14.7} \\
 & SUNet (R50, IN) & \mcell{20.2}{1.8}{15.7}{25.2} & \mcell{38.1}{3.8}{25.3}{48.6} & \mcell{26.0}{2.4}{17.0}{36.2} & \mcell{\underline{12.7}}{2.4}{4.8}{21.2} & \mcell{\underline{4.1}}{0.3}{2.1}{6.7} & \mcell{20.3}{1.9}{16.5}{23.4} & \mcell{\underline{20.8}}{0.1}{15.4}{24.7} & \mcell{22.8}{2.2}{16.1}{30.9} & \mcell{\underline{25.4}}{6.8}{12.7}{33.1} & \mcell{\underline{12.0}}{0.3}{7.0}{16.5} \\
 & SUNet (ViT-L, IN) & \mcell{\underline{26.7}}{1.9}{21.6}{30.7} & \mcell{\underline{48.7}}{5.0}{40.3}{56.8} & \mcell{33.6}{2.1}{24.4}{43.9} & \mcell{\underline{21.4}}{1.8}{6.1}{32.3} & \mcell{3.1}{0.2}{1.5}{5.0} & \mcell{22.6}{0.5}{17.6}{25.2} & \mcell{\underline{20.0}}{0.3}{15.9}{23.1} & \mcell{\underline{24.7}}{1.2}{17.1}{34.0} & \mcell{\underline{36.2}}{1.3}{19.9}{41.9} & \mcell{9.4}{0.3}{5.5}{12.9} \\
 & SUNet (Swin-T, IN) & \mcell{21.8}{2.7}{16.9}{26.3} & \mcell{41.3}{7.1}{28.9}{51.8} & \mcell{27.5}{2.6}{19.6}{36.4} & \mcell{\underline{14.1}}{2.4}{4.1}{23.5} & \mcell{\underline{4.4}}{0.5}{2.4}{7.1} & \mcell{20.6}{0.8}{16.3}{23.0} & \mcell{19.6}{0.6}{15.1}{22.9} & \mcell{23.9}{0.7}{17.8}{30.9} & \mcell{\underline{27.2}}{4.1}{12.4}{34.0} & \mcell{\underline{11.7}}{0.9}{7.1}{15.8} \\
\cmidrule(l){2-12}
 & SUNet (R50, FLAIR) & \mcell{\underline{24.4}}{3.2}{19.6}{29.5} & \mcell{42.2}{3.7}{29.2}{53.2} & \mcell{33.9}{3.7}{25.2}{43.4} & \mcell{\underline{16.6}}{5.2}{7.1}{26.3} & \mcell{\underline{5.0}}{0.2}{2.6}{8.1} & \mcell{\underline{22.1}}{2.6}{18.2}{25.4} & \mcell{\textbf{22.1}}{1.0}{17.0}{26.0} & \mcell{\underline{25.9}}{3.1}{19.8}{34.0} & \mcell{\underline{27.4}}{9.7}{13.5}{35.9} & \mcell{\textbf{13.2}}{0.3}{7.8}{17.9} \\
 & SUNet (ViT-L, RETFound) & \mcell{25.2}{1.6}{19.7}{29.3} & \mcell{46.0}{1.8}{35.6}{53.1} & \mcell{31.3}{3.5}{21.1}{40.8} & \mcell{\underline{19.9}}{3.8}{6.7}{29.9} & \mcell{3.6}{0.2}{1.9}{5.6} & \mcell{22.2}{0.9}{17.7}{24.7} & \mcell{\underline{19.7}}{0.5}{15.6}{22.9} & \mcell{23.9}{0.7}{16.5}{31.7} & \mcell{\underline{34.0}}{2.7}{19.7}{39.6} & \mcell{\underline{11.2}}{0.3}{6.8}{14.8} \\
 & SUNet (ViT-B, MedSAM) & \mcell{\textbf{30.1}}{2.7}{25.3}{34.7} & \mcell{\underline{46.3}}{6.7}{33.7}{56.0} & \mcell{\textbf{45.6}}{4.2}{35.7}{56.1} & \mcell{\underline{24.3}}{2.1}{11.1}{37.2} & \mcell{\underline{4.4}}{0.1}{2.4}{6.8} & \mcell{\textbf{25.0}}{0.5}{21.3}{27.5} & \mcell{\underline{20.6}}{0.2}{16.3}{23.8} & \mcell{\underline{31.1}}{1.3}{22.6}{40.6} & \mcell{\underline{37.6}}{1.3}{26.1}{43.1} & \mcell{\underline{10.8}}{0.2}{6.1}{15.1} \\
 & SUNet (Swin-B, RetSAM)$^\S$ & \mcell{\underline{27.1}}{2.1}{21.8}{31.3} & \mcell{\underline{52.2}}{4.3}{38.8}{61.1} & \mcell{35.2}{5.7}{24.5}{46.8} & \mcell{\underline{16.0}}{1.2}{4.9}{26.8} & \mcell{\underline{4.8}}{0.4}{2.7}{7.7} & \mcell{\underline{23.0}}{0.9}{18.5}{25.7} & \mcell{20.1}{0.4}{15.2}{23.7} & \mcell{\underline{27.4}}{3.0}{19.6}{36.5} & \mcell{\underline{31.5}}{1.6}{17.5}{37.3} & \mcell{\textbf{13.2}}{0.6}{8.3}{17.7} \\
 & RetSAM (Swin-B, own dec.)$^\S$ & \mcell{\underline{27.5}}{0.8}{22.4}{31.4} & \mcell{45.7}{3.9}{35.7}{53.1} & \mcell{34.3}{2.6}{24.4}{46.0} & \mcell{\underline{25.4}}{2.4}{12.6}{36.2} & \mcell{\underline{4.5}}{0.4}{2.5}{6.6} & \mcell{\underline{24.3}}{0.3}{20.5}{26.6} & \mcell{19.6}{0.4}{14.9}{23.3} & \mcell{\underline{28.5}}{1.1}{20.9}{37.6} & \mcell{\underline{36.9}}{0.5}{25.7}{41.3} & \mcell{\underline{12.4}}{0.3}{7.8}{16.1} \\
\midrule
\multirow{30}{*}{\rotatebox[origin=c]{90}{FGADR}} & U-Net (R50) & \mcell{24.2}{6.5}{16.4}{32.6} & \mcell{51.0}{9.3}{36.0}{63.3} & \mcell{36.4}{11.0}{22.6}{50.8} & \mcell{\underline{9.5}}{7.2}{0.3}{22.5} & \mcell{0.1}{0.0}{0.0}{0.2} & \mcell{12.7}{4.1}{7.2}{18.2} & \mcell{13.1}{1.6}{10.2}{15.7} & \mcell{19.6}{2.9}{10.8}{32.4} & \mcell{\underline{17.7}}{11.8}{0.0}{32.5} & \mcell{0.2}{0.3}{0.0}{0.9} \\
 & U-Net++ (R50) & \mcell{20.7}{3.7}{13.8}{28.0} & \mcell{47.5}{12.6}{28.7}{63.1} & \mcell{32.3}{5.8}{19.7}{47.7} & \mcell{\underline{2.7}}{2.7}{0.1}{11.7} & \mcell{0.0}{0.0}{0.0}{0.1} & \mcell{7.9}{0.3}{5.4}{11.1} & \mcell{11.8}{1.3}{9.3}{14.1} & \mcell{14.3}{2.6}{7.3}{24.7} & \mcell{\underline{5.4}}{3.1}{0.0}{12.9} & \mcell{0.0}{0.0}{0.0}{0.1} \\
 & DeepLabV3+ (R50) & \mcell{22.1}{3.6}{16.8}{28.2} & \mcell{\underline{51.8}}{11.2}{37.9}{64.6} & \mcell{31.6}{2.4}{20.1}{45.5} & \mcell{\underline{4.8}}{3.2}{0.4}{15.4} & \mcell{0.1}{0.0}{0.0}{0.1} & \mcell{10.4}{1.9}{6.8}{14.7} & \mcell{12.7}{1.9}{8.7}{16.7} & \mcell{19.5}{0.3}{10.5}{33.1} & \mcell{\underline{9.3}}{5.3}{0.0}{17.6} & \mcell{0.0}{0.0}{0.0}{0.2} \\
 & FPN (R50) & \mcell{25.2}{5.4}{16.9}{33.4} & \mcell{\underline{55.2}}{14.4}{35.0}{70.9} & \mcell{34.5}{3.7}{20.7}{48.7} & \mcell{\underline{11.1}}{3.9}{0.7}{26.9} & \mcell{0.1}{0.1}{0.0}{0.2} & \mcell{10.5}{2.1}{6.8}{16.7} & \mcell{19.1}{4.7}{13.9}{24.5} & \mcell{17.0}{1.2}{7.4}{30.1} & \mcell{\underline{6.1}}{3.5}{0.0}{23.7} & \mcell{0.0}{0.0}{0.0}{0.0} \\
 & nnU-Net (2D) & \mcell{\underline{32.7}}{0.5}{25.5}{38.4} & \mcell{54.3}{2.1}{41.7}{63.2} & \mcell{47.2}{2.6}{37.6}{57.3} & \mcell{\underline{26.9}}{2.2}{4.3}{50.3} & \mcell{\textbf{2.3}}{0.4}{1.1}{3.6} & \mcell{\textbf{29.1}}{0.7}{20.7}{33.8} & \mcell{\underline{24.2}}{0.9}{20.9}{27.9} & \mcell{42.2}{2.8}{33.4}{51.8} & \mcell{\textbf{43.5}}{1.0}{11.0}{60.5} & \mcell{\textbf{6.7}}{1.1}{3.2}{10.1} \\
\cmidrule(l){2-12}
 & SegFormer & \mcell{15.9}{3.7}{8.3}{22.9} & \mcell{22.7}{7.2}{14.0}{33.9} & \mcell{15.0}{2.6}{9.2}{23.5} & \mcell{\underline{25.9}}{5.0}{0.0}{48.3} & \mcell{0.0}{0.0}{0.0}{0.1} & \mcell{15.9}{2.1}{6.2}{19.9} & \mcell{17.7}{4.5}{11.5}{22.7} & \mcell{8.1}{0.9}{3.6}{14.5} & \mcell{\underline{37.7}}{4.9}{0.0}{51.7} & \mcell{0.2}{0.3}{0.0}{0.7} \\
 & UPerNet (Swin-T) & \mcell{21.2}{2.7}{17.0}{27.1} & \mcell{28.3}{10.7}{15.5}{43.4} & \mcell{\underline{51.4}}{2.2}{39.4}{60.0} & \mcell{\underline{5.0}}{0.4}{0.0}{21.5} & \mcell{0.0}{0.0}{0.0}{0.0} & \mcell{13.5}{1.4}{9.3}{17.7} & \mcell{12.7}{0.3}{9.5}{15.9} & \mcell{26.4}{3.5}{16.9}{39.7} & \mcell{\underline{14.8}}{2.8}{0.0}{24.2} & \mcell{0.0}{0.1}{0.0}{0.2} \\
 & SUNet (R50, IN) & \mcell{25.8}{1.8}{18.8}{31.8} & \mcell{\underline{62.8}}{1.3}{51.3}{69.1} & \mcell{17.4}{0.7}{9.2}{29.2} & \mcell{\underline{22.7}}{8.7}{0.7}{38.9} & \mcell{0.3}{0.2}{0.1}{1.4} & \mcell{16.7}{1.6}{9.3}{21.1} & \mcell{17.1}{2.6}{13.1}{21.1} & \mcell{17.8}{1.8}{9.3}{29.4} & \mcell{\underline{30.1}}{7.8}{0.2}{43.8} & \mcell{1.9}{1.0}{0.2}{4.3} \\
 & SUNet (ViT-L, IN) & \mcell{\underline{30.8}}{1.1}{25.4}{34.7} & \mcell{\textbf{70.4}}{0.8}{59.7}{75.3} & \mcell{38.7}{2.5}{27.2}{46.9} & \mcell{\underline{13.9}}{2.4}{0.7}{27.2} & \mcell{\underline{0.3}}{0.3}{0.0}{1.9} & \mcell{\underline{22.2}}{1.8}{14.8}{26.0} & \mcell{\underline{25.7}}{1.1}{19.7}{30.1} & \mcell{31.2}{2.6}{23.0}{41.4} & \mcell{\underline{30.5}}{4.8}{5.0}{41.3} & \mcell{1.5}{0.7}{0.0}{4.4} \\
 & SUNet (Swin-T, IN) & \mcell{24.8}{3.3}{18.4}{30.7} & \mcell{\underline{56.4}}{0.7}{40.8}{66.9} & \mcell{29.7}{8.0}{17.4}{43.4} & \mcell{\underline{12.9}}{6.9}{0.3}{28.0} & \mcell{0.0}{0.0}{0.0}{0.1} & \mcell{14.7}{1.7}{9.9}{18.3} & \mcell{20.6}{2.0}{16.9}{24.0} & \mcell{22.7}{2.3}{14.6}{33.3} & \mcell{\underline{15.6}}{4.3}{0.0}{25.6} & \mcell{0.0}{0.0}{0.0}{0.0} \\
\cmidrule(l){2-12}
 & SUNet (R50, FLAIR) & \mcell{\underline{28.6}}{3.4}{20.6}{34.5} & \mcell{\underline{63.0}}{4.7}{54.3}{70.8} & \mcell{23.8}{9.3}{11.9}{40.1} & \mcell{\textbf{27.5}}{4.3}{1.3}{43.0} & \mcell{0.1}{0.0}{0.0}{0.3} & \mcell{19.1}{1.5}{11.5}{23.0} & \mcell{\underline{21.1}}{4.1}{16.4}{26.5} & \mcell{21.7}{3.7}{12.3}{33.3} & \mcell{\underline{33.1}}{3.3}{3.6}{44.4} & \mcell{0.4}{0.4}{0.0}{1.5} \\
 & SUNet (ViT-L, RETFound) & \mcell{28.2}{0.8}{24.1}{32.3} & \mcell{58.8}{2.2}{49.5}{64.6} & \mcell{42.6}{3.7}{34.2}{52.2} & \mcell{\underline{10.5}}{1.9}{0.3}{19.7} & \mcell{\underline{1.0}}{0.2}{0.4}{2.4} & \mcell{17.3}{0.9}{13.2}{21.4} & \mcell{19.6}{1.8}{14.5}{23.8} & \mcell{30.9}{1.4}{22.7}{42.4} & \mcell{\underline{13.8}}{1.2}{0.0}{27.9} & \mcell{\underline{5.0}}{0.6}{2.0}{8.6} \\
 & SUNet (ViT-B, MedSAM) & \mcell{\textbf{37.7}}{3.1}{32.3}{44.0} & \mcell{\underline{68.1}}{4.7}{57.8}{77.8} & \mcell{\textbf{62.5}}{1.2}{54.5}{69.5} & \mcell{\underline{19.8}}{8.4}{1.7}{41.1} & \mcell{0.5}{0.1}{0.2}{1.1} & \mcell{\underline{27.9}}{4.2}{22.2}{34.6} & \mcell{\textbf{33.7}}{8.0}{24.6}{46.4} & \mcell{\textbf{51.3}}{2.0}{42.4}{60.6} & \mcell{\underline{24.6}}{14.3}{0.0}{43.3} & \mcell{2.2}{0.5}{0.8}{3.8} \\
 & SUNet (Swin-B, RetSAM)$^\S$ & \mcell{18.7}{3.4}{11.5}{25.6} & \mcell{35.8}{4.1}{20.5}{49.1} & \mcell{21.8}{10.4}{9.8}{38.9} & \mcell{\underline{17.3}}{4.9}{0.2}{28.8} & \mcell{0.0}{0.0}{0.0}{0.1} & \mcell{16.3}{3.9}{9.9}{21.2} & \mcell{\underline{22.5}}{3.1}{16.5}{27.6} & \mcell{21.0}{9.2}{10.1}{34.3} & \mcell{\underline{21.6}}{5.4}{0.2}{32.3} & \mcell{0.0}{0.0}{0.0}{0.0} \\
 & RetSAM (Swin-B, own dec.)$^\S$ & \mcell{\underline{31.3}}{5.1}{22.9}{37.5} & \mcell{\underline{60.3}}{8.6}{42.7}{71.1} & \mcell{39.5}{2.9}{31.9}{47.5} & \mcell{\underline{25.0}}{12.8}{1.1}{44.1} & \mcell{0.4}{0.3}{0.1}{0.9} & \mcell{\underline{20.0}}{3.9}{14.1}{25.4} & \mcell{\underline{24.5}}{5.6}{18.3}{31.9} & \mcell{30.3}{0.9}{22.2}{40.6} & \mcell{\underline{25.3}}{10.7}{1.5}{42.0} & \mcell{0.1}{0.2}{0.0}{0.5} \\
\bottomrule
\end{tabular}}
\end{table}
        \begin{table}[H]
\centering
\caption{External evaluation on MAPLES-DR (60 images): AUPR and Dice (\%), mean $\pm$ SD over three seeds, 95\% CI below. Bold: best per column and training set; underlined: not significantly different from it (two-sided paired bootstrap, Holm-adjusted $p \geq 0.05$). \S: see Table~\ref{tab:external-results}.}
\label{tab:results-final-ood-maples-ci}
\tabfont
\fitpage{%
\begin{tabular}{ll *{10}{c}}
\toprule
 &  & \multicolumn{5}{c}{AUPR} & \multicolumn{5}{c}{Dice} \\
\cmidrule(lr){3-7}\cmidrule(lr){8-12}
 & Model & mAUPR & EX & HE & SE & MA & mDice & EX & HE & SE & MA \\
\midrule
\multirow{30}{*}{\rotatebox[origin=c]{90}{IDRiD}} & U-Net (R50) & \mcell{\underline{28.8}}{1.2}{22.4}{35.7} & \mcell{55.8}{2.5}{33.8}{67.7} & \mcell{22.7}{4.3}{11.7}{39.9} & \mcell{\underline{7.0}}{0.4}{0.4}{22.9} & \mcell{\underline{29.7}}{0.6}{23.7}{35.4} & \mcell{\underline{32.2}}{0.8}{25.8}{41.0} & \mcell{\underline{57.5}}{0.6}{43.0}{65.1} & \mcell{14.4}{1.9}{4.7}{42.9} & \mcell{\underline{18.7}}{1.5}{4.4}{31.8} & \mcell{\textbf{38.1}}{0.9}{33.1}{42.8} \\
 & U-Net++ (R50) & \mcell{\underline{27.9}}{0.3}{21.3}{33.7} & \mcell{54.0}{2.2}{30.2}{66.6} & \mcell{24.4}{3.5}{12.9}{41.1} & \mcell{\underline{5.9}}{1.2}{0.2}{17.3} & \mcell{27.4}{0.6}{21.8}{32.8} & \mcell{\underline{32.8}}{0.3}{25.8}{40.8} & \mcell{\underline{57.1}}{1.5}{40.2}{65.7} & \mcell{\underline{21.0}}{4.6}{7.9}{48.3} & \mcell{\underline{16.9}}{2.0}{3.1}{29.1} & \mcell{\underline{36.3}}{1.9}{31.1}{41.2} \\
 & DeepLabV3+ (R50) & \mcell{\underline{33.7}}{0.3}{27.0}{39.3} & \mcell{\textbf{62.5}}{1.4}{38.8}{74.1} & \mcell{\underline{36.6}}{0.6}{21.7}{52.2} & \mcell{\underline{4.6}}{0.8}{0.2}{17.8} & \mcell{\textbf{30.9}}{0.8}{25.3}{36.0} & \mcell{\underline{37.8}}{1.6}{30.6}{43.7} & \mcell{\textbf{61.0}}{1.1}{44.4}{69.8} & \mcell{\underline{38.0}}{6.6}{19.7}{55.6} & \mcell{\underline{16.2}}{0.7}{2.3}{29.3} & \mcell{\underline{36.1}}{0.7}{31.2}{40.3} \\
 & FPN (R50) & \mcell{\underline{33.2}}{1.0}{25.8}{38.8} & \mcell{\underline{60.5}}{2.2}{36.3}{73.2} & \mcell{\underline{38.8}}{2.4}{22.8}{55.1} & \mcell{\underline{4.2}}{0.3}{0.5}{14.1} & \mcell{\underline{29.4}}{0.4}{24.0}{34.4} & \mcell{\underline{35.6}}{1.9}{28.3}{42.4} & \mcell{\underline{60.9}}{0.5}{44.5}{68.9} & \mcell{\underline{33.0}}{6.4}{14.3}{56.5} & \mcell{\underline{12.0}}{2.9}{1.6}{23.0} & \mcell{\underline{36.5}}{0.9}{31.9}{40.8} \\
 & nnU-Net (2D) & \mcell{\textbf{34.2}}{0.5}{26.9}{39.9} & \mcell{\underline{59.0}}{1.8}{35.8}{71.3} & \mcell{\textbf{43.3}}{0.4}{26.7}{58.4} & \mcell{\underline{8.0}}{2.0}{0.7}{22.5} & \mcell{\underline{26.5}}{0.6}{22.3}{31.6} & \mcell{\underline{39.1}}{1.4}{31.7}{44.4} & \mcell{\underline{58.8}}{1.1}{41.3}{67.9} & \mcell{\textbf{48.1}}{2.9}{33.5}{59.4} & \mcell{\underline{21.5}}{3.5}{4.5}{38.4} & \mcell{28.1}{0.1}{25.1}{31.1} \\
\cmidrule(l){2-12}
 & SegFormer & \mcell{\underline{32.1}}{1.1}{24.3}{38.8} & \mcell{\underline{60.6}}{2.2}{36.5}{73.7} & \mcell{28.8}{4.4}{15.5}{42.6} & \mcell{\textbf{9.4}}{2.0}{0.7}{26.5} & \mcell{\underline{29.4}}{1.1}{23.8}{34.8} & \mcell{\underline{37.2}}{1.0}{29.9}{42.1} & \mcell{\underline{59.5}}{1.3}{41.9}{68.3} & \mcell{\underline{36.1}}{8.5}{21.7}{47.9} & \mcell{\underline{19.3}}{3.2}{4.9}{32.4} & \mcell{34.0}{1.5}{29.3}{38.2} \\
 & UPerNet (Swin-T) & \mcell{\underline{33.9}}{0.3}{26.2}{40.6} & \mcell{\underline{59.1}}{0.7}{33.5}{72.1} & \mcell{\underline{39.1}}{1.4}{23.1}{53.1} & \mcell{\underline{8.1}}{1.7}{0.6}{27.3} & \mcell{\underline{29.2}}{0.8}{24.1}{33.9} & \mcell{\textbf{40.6}}{0.6}{33.6}{45.3} & \mcell{\underline{58.9}}{0.6}{42.0}{67.2} & \mcell{\underline{46.4}}{0.7}{32.8}{56.3} & \mcell{\textbf{22.3}}{2.8}{5.2}{36.3} & \mcell{35.0}{0.3}{30.1}{39.3} \\
 & SUNet (R50, IN) & \mcell{25.5}{0.3}{19.9}{30.2} & \mcell{38.6}{1.5}{23.3}{50.6} & \mcell{29.4}{2.5}{16.2}{42.7} & \mcell{\underline{4.8}}{1.0}{0.9}{11.9} & \mcell{\underline{29.2}}{3.0}{24.0}{34.8} & \mcell{31.1}{0.4}{24.5}{36.1} & \mcell{41.8}{4.5}{23.8}{53.9} & \mcell{33.1}{3.4}{18.8}{45.8} & \mcell{\underline{11.9}}{1.7}{3.8}{20.6} & \mcell{\underline{37.5}}{1.9}{33.0}{41.5} \\
 & SUNet (ViT-L, IN) & \mcell{20.4}{1.2}{14.1}{25.7} & \mcell{35.0}{1.5}{18.5}{47.9} & \mcell{28.3}{1.5}{13.8}{41.2} & \mcell{\underline{4.0}}{0.8}{0.3}{11.7} & \mcell{14.3}{3.0}{10.4}{18.5} & \mcell{18.0}{2.2}{12.7}{22.5} & \mcell{31.6}{3.8}{15.9}{43.5} & \mcell{11.8}{2.7}{5.6}{18.4} & \mcell{\underline{6.1}}{0.5}{1.3}{12.2} & \mcell{22.7}{3.6}{18.3}{27.4} \\
 & SUNet (Swin-T, IN) & \mcell{26.8}{0.7}{20.7}{31.5} & \mcell{40.7}{1.6}{23.9}{53.0} & \mcell{33.3}{1.1}{19.5}{46.0} & \mcell{\underline{6.6}}{1.4}{1.5}{14.4} & \mcell{26.5}{2.1}{21.5}{31.3} & \mcell{32.3}{2.8}{25.6}{37.1} & \mcell{44.8}{3.9}{27.2}{56.5} & \mcell{\underline{37.3}}{8.6}{21.9}{49.6} & \mcell{\underline{11.1}}{1.8}{3.6}{18.9} & \mcell{\underline{35.9}}{2.0}{31.6}{39.9} \\
\cmidrule(l){2-12}
 & SUNet (R50, FLAIR) & \mcell{27.2}{0.5}{21.1}{32.0} & \mcell{41.0}{1.3}{25.4}{52.2} & \mcell{\underline{34.3}}{2.5}{20.7}{47.1} & \mcell{\underline{5.8}}{1.3}{1.0}{14.3} & \mcell{27.6}{0.7}{22.9}{32.3} & \mcell{32.1}{3.0}{25.1}{37.1} & \mcell{44.8}{3.8}{26.7}{56.4} & \mcell{\underline{33.3}}{10.9}{18.0}{47.1} & \mcell{\underline{12.4}}{2.4}{4.0}{21.7} & \mcell{\underline{37.8}}{1.8}{33.3}{42.1} \\
 & SUNet (ViT-L, RETFound) & \mcell{27.3}{0.8}{20.9}{32.5} & \mcell{38.8}{0.8}{20.8}{52.8} & \mcell{\underline{40.1}}{1.8}{25.9}{52.9} & \mcell{\underline{6.0}}{0.9}{0.9}{14.9} & \mcell{24.3}{3.3}{19.2}{29.7} & \mcell{26.4}{2.5}{19.7}{31.6} & \mcell{36.4}{4.3}{20.1}{49.3} & \mcell{26.4}{4.1}{15.8}{35.7} & \mcell{\underline{10.0}}{1.3}{2.8}{18.2} & \mcell{\underline{32.9}}{4.1}{27.6}{38.3} \\
 & SUNet (ViT-B, MedSAM) & \mcell{28.1}{2.5}{21.3}{33.6} & \mcell{39.8}{3.8}{21.2}{53.4} & \mcell{\underline{37.0}}{3.0}{22.3}{50.7} & \mcell{\underline{8.7}}{2.6}{1.6}{19.5} & \mcell{26.9}{0.4}{21.9}{31.7} & \mcell{31.6}{0.4}{24.9}{36.1} & \mcell{41.5}{4.0}{23.2}{53.8} & \mcell{\underline{35.7}}{2.4}{23.3}{45.7} & \mcell{\underline{13.2}}{0.9}{4.5}{22.8} & \mcell{\underline{36.0}}{1.3}{31.4}{40.3} \\
 & SUNet (Swin-B, RetSAM)$^\S$ & \mcell{26.2}{1.0}{19.6}{31.3} & \mcell{39.8}{0.9}{22.6}{52.1} & \mcell{31.6}{0.5}{16.6}{45.5} & \mcell{\underline{5.5}}{0.7}{0.8}{14.4} & \mcell{\underline{27.9}}{4.5}{22.1}{34.3} & \mcell{31.1}{1.9}{24.1}{35.5} & \mcell{43.9}{2.6}{25.0}{55.5} & \mcell{36.2}{5.6}{22.8}{47.2} & \mcell{\underline{8.9}}{2.3}{2.6}{16.7} & \mcell{\underline{35.5}}{2.2}{31.4}{39.4} \\
 & RetSAM (Swin-B, own dec.)$^\S$ & \mcell{\underline{31.0}}{0.7}{23.6}{36.2} & \mcell{50.4}{1.6}{26.5}{63.7} & \mcell{\underline{40.1}}{1.1}{23.1}{55.3} & \mcell{\underline{7.1}}{1.5}{1.1}{18.4} & \mcell{26.3}{1.9}{21.6}{31.2} & \mcell{\underline{38.5}}{1.1}{31.7}{42.7} & \mcell{\underline{57.6}}{1.5}{38.0}{66.7} & \mcell{\underline{47.4}}{1.7}{33.1}{58.5} & \mcell{\underline{15.5}}{4.8}{5.3}{26.9} & \mcell{33.3}{0.8}{29.4}{37.1} \\
\midrule
\multirow{30}{*}{\rotatebox[origin=c]{90}{DDR}} & U-Net (R50) & \mcell{26.6}{5.1}{20.0}{33.1} & \mcell{\underline{60.5}}{4.2}{41.9}{71.1} & \mcell{14.6}{11.9}{2.0}{29.0} & \mcell{\underline{7.6}}{3.2}{0.6}{19.5} & \mcell{23.7}{2.2}{16.8}{30.7} & \mcell{21.0}{1.5}{15.5}{25.8} & \mcell{\underline{40.9}}{1.8}{28.3}{49.0} & \mcell{3.4}{1.7}{1.0}{10.6} & \mcell{\underline{13.6}}{2.1}{1.9}{24.8} & \mcell{\textbf{26.1}}{1.1}{19.4}{32.3} \\
 & U-Net++ (R50) & \mcell{25.9}{1.5}{20.6}{31.3} & \mcell{\underline{58.4}}{2.6}{40.4}{69.3} & \mcell{12.6}{4.7}{5.3}{21.2} & \mcell{\underline{9.9}}{2.2}{1.4}{25.3} & \mcell{22.8}{2.2}{16.2}{29.3} & \mcell{21.5}{1.1}{16.1}{25.9} & \mcell{\underline{41.4}}{1.0}{28.5}{49.4} & \mcell{1.6}{1.1}{0.4}{4.7} & \mcell{\underline{17.1}}{5.1}{3.9}{29.7} & \mcell{\underline{25.8}}{1.0}{19.4}{31.7} \\
 & DeepLabV3+ (R50) & \mcell{27.0}{3.1}{21.6}{33.4} & \mcell{\underline{53.1}}{1.4}{37.6}{65.3} & \mcell{25.0}{12.5}{10.9}{44.5} & \mcell{\underline{6.8}}{3.0}{0.4}{17.9} & \mcell{23.2}{1.7}{16.6}{30.2} & \mcell{24.3}{4.7}{17.1}{31.2} & \mcell{37.9}{2.2}{25.3}{45.7} & \mcell{21.7}{21.1}{1.2}{49.0} & \mcell{\underline{12.9}}{2.3}{0.1}{24.2} & \mcell{\underline{24.8}}{1.0}{18.1}{30.9} \\
 & FPN (R50) & \mcell{\underline{30.8}}{1.2}{24.7}{38.4} & \mcell{\underline{62.6}}{0.3}{44.6}{74.1} & \mcell{\underline{37.8}}{10.7}{19.9}{57.4} & \mcell{\underline{6.6}}{2.0}{0.7}{22.1} & \mcell{\underline{16.1}}{13.3}{5.2}{29.8} & \mcell{26.7}{0.4}{20.1}{32.7} & \mcell{40.2}{0.4}{28.6}{47.6} & \mcell{\underline{38.5}}{13.9}{18.8}{56.6} & \mcell{\underline{12.8}}{3.8}{0.0}{27.9} & \mcell{\underline{15.2}}{9.2}{5.7}{24.9} \\
 & nnU-Net (2D) & \mcell{\textbf{38.8}}{1.1}{31.2}{44.4} & \mcell{\textbf{62.7}}{0.2}{41.6}{73.3} & \mcell{\underline{46.0}}{0.8}{29.6}{59.9} & \mcell{\underline{21.8}}{1.4}{7.1}{37.1} & \mcell{\underline{24.5}}{3.8}{18.5}{30.7} & \mcell{\underline{36.2}}{0.1}{29.2}{40.8} & \mcell{\underline{43.2}}{0.5}{29.1}{50.4} & \mcell{\underline{47.3}}{0.4}{34.0}{57.6} & \mcell{\underline{32.3}}{0.7}{13.0}{45.8} & \mcell{\underline{22.1}}{1.1}{18.1}{25.8} \\
\cmidrule(l){2-12}
 & SegFormer & \mcell{\underline{36.1}}{1.8}{29.1}{41.8} & \mcell{\underline{57.7}}{1.7}{41.0}{67.5} & \mcell{\underline{44.4}}{1.4}{28.0}{57.4} & \mcell{\underline{13.0}}{4.2}{0.3}{28.1} & \mcell{\textbf{29.1}}{1.5}{23.4}{34.6} & \mcell{\underline{33.8}}{1.1}{26.4}{38.4} & \mcell{\underline{43.3}}{1.1}{32.1}{49.4} & \mcell{\underline{47.8}}{0.9}{33.5}{58.2} & \mcell{\underline{20.9}}{5.1}{1.2}{35.4} & \mcell{\underline{23.2}}{2.4}{17.5}{28.8} \\
 & UPerNet (Swin-T) & \mcell{\underline{33.0}}{3.5}{26.1}{40.5} & \mcell{\underline{59.1}}{1.8}{41.8}{69.0} & \mcell{\underline{33.1}}{11.1}{16.8}{53.6} & \mcell{\underline{14.0}}{3.0}{1.8}{32.1} & \mcell{26.0}{1.3}{20.2}{31.9} & \mcell{\underline{31.3}}{3.7}{23.4}{38.2} & \mcell{\textbf{45.1}}{1.4}{33.6}{51.4} & \mcell{\underline{35.6}}{15.4}{14.1}{57.1} & \mcell{\underline{19.7}}{3.9}{2.8}{35.5} & \mcell{\underline{24.9}}{0.4}{18.2}{31.0} \\
 & SUNet (R50, IN) & \mcell{28.7}{1.5}{22.1}{34.6} & \mcell{\underline{48.7}}{3.1}{32.8}{59.6} & \mcell{\underline{34.1}}{3.4}{18.8}{51.7} & \mcell{\underline{8.7}}{2.7}{0.5}{19.8} & \mcell{23.4}{2.6}{16.5}{30.2} & \mcell{\underline{29.7}}{2.0}{22.4}{36.1} & \mcell{\underline{42.4}}{0.6}{31.7}{48.2} & \mcell{\underline{32.7}}{11.2}{14.1}{53.7} & \mcell{\underline{18.1}}{2.5}{2.4}{30.4} & \mcell{\underline{25.5}}{0.5}{19.0}{31.2} \\
 & SUNet (ViT-L, IN) & \mcell{32.1}{0.6}{25.1}{37.4} & \mcell{\underline{60.7}}{3.1}{40.6}{72.0} & \mcell{\underline{38.3}}{1.4}{22.2}{50.5} & \mcell{\underline{10.2}}{1.4}{0.8}{27.5} & \mcell{19.2}{1.1}{14.3}{23.9} & \mcell{\underline{32.1}}{0.5}{25.1}{36.7} & \mcell{\underline{41.0}}{0.7}{29.8}{47.8} & \mcell{\underline{44.6}}{1.2}{29.3}{54.3} & \mcell{\underline{21.5}}{2.0}{4.2}{38.6} & \mcell{21.2}{1.7}{16.2}{25.8} \\
 & SUNet (Swin-T, IN) & \mcell{32.3}{1.2}{24.9}{37.9} & \mcell{\underline{53.7}}{2.5}{34.9}{64.1} & \mcell{\underline{39.2}}{2.9}{21.7}{54.7} & \mcell{\underline{12.0}}{1.6}{1.6}{25.1} & \mcell{24.3}{1.9}{18.3}{30.2} & \mcell{\underline{33.3}}{0.5}{26.4}{38.0} & \mcell{41.6}{0.7}{29.6}{48.3} & \mcell{\underline{45.3}}{2.5}{29.6}{56.8} & \mcell{\underline{20.5}}{4.0}{4.5}{34.8} & \mcell{\underline{25.7}}{0.6}{19.9}{30.9} \\
\cmidrule(l){2-12}
 & SUNet (R50, FLAIR) & \mcell{\underline{33.0}}{4.1}{25.1}{39.8} & \mcell{\underline{55.2}}{3.4}{37.9}{66.8} & \mcell{\underline{40.6}}{12.7}{20.8}{58.1} & \mcell{\underline{13.8}}{1.7}{1.1}{26.7} & \mcell{22.4}{2.2}{16.1}{29.1} & \mcell{\underline{32.0}}{3.2}{24.5}{38.2} & \mcell{\underline{44.2}}{0.4}{33.5}{50.4} & \mcell{\underline{38.2}}{17.0}{17.5}{56.2} & \mcell{\underline{20.5}}{4.6}{1.2}{35.7} & \mcell{\underline{25.0}}{0.7}{18.5}{30.8} \\
 & SUNet (ViT-L, RETFound) & \mcell{34.7}{0.6}{27.0}{40.4} & \mcell{\underline{62.5}}{1.4}{40.0}{73.6} & \mcell{\underline{44.0}}{2.9}{27.4}{57.3} & \mcell{\underline{11.2}}{0.8}{0.6}{27.2} & \mcell{21.1}{2.3}{15.6}{26.5} & \mcell{\underline{34.0}}{0.5}{26.6}{39.3} & \mcell{\underline{44.5}}{0.7}{31.8}{51.5} & \mcell{\underline{47.8}}{0.9}{33.8}{57.6} & \mcell{\underline{21.6}}{1.5}{2.3}{38.8} & \mcell{\underline{22.3}}{1.3}{17.2}{27.1} \\
 & SUNet (ViT-B, MedSAM) & \mcell{\underline{38.0}}{1.0}{29.7}{44.1} & \mcell{\underline{60.3}}{1.4}{38.6}{71.7} & \mcell{\textbf{47.3}}{1.5}{30.7}{60.3} & \mcell{\textbf{23.0}}{0.9}{4.0}{39.8} & \mcell{21.5}{0.5}{15.5}{26.9} & \mcell{\textbf{37.7}}{0.3}{29.3}{42.2} & \mcell{\underline{43.2}}{0.8}{30.7}{49.8} & \mcell{\underline{47.5}}{0.2}{32.2}{58.5} & \mcell{\textbf{36.7}}{0.7}{10.8}{49.2} & \mcell{\underline{23.3}}{0.7}{17.4}{28.4} \\
 & SUNet (Swin-B, RetSAM)$^\S$ & \mcell{32.5}{1.0}{25.1}{38.1} & \mcell{\underline{55.8}}{4.3}{34.2}{68.7} & \mcell{\underline{40.9}}{2.2}{24.4}{55.0} & \mcell{\underline{11.3}}{1.8}{1.1}{27.5} & \mcell{21.8}{1.4}{16.2}{27.2} & \mcell{\underline{34.2}}{0.9}{26.8}{39.6} & \mcell{\underline{43.2}}{2.0}{30.5}{50.0} & \mcell{\underline{46.2}}{1.2}{31.2}{57.6} & \mcell{\underline{21.8}}{1.2}{3.6}{39.6} & \mcell{\underline{25.4}}{0.7}{19.9}{30.5} \\
 & RetSAM (Swin-B, own dec.)$^\S$ & \mcell{\underline{34.8}}{1.0}{27.4}{40.8} & \mcell{\underline{54.5}}{1.3}{33.9}{67.0} & \mcell{\underline{42.9}}{1.8}{28.2}{56.0} & \mcell{\underline{18.7}}{3.3}{1.9}{35.1} & \mcell{23.3}{1.2}{17.1}{29.0} & \mcell{\underline{34.7}}{1.3}{26.7}{39.6} & \mcell{41.1}{0.3}{28.6}{48.0} & \mcell{\textbf{48.2}}{2.3}{33.3}{59.4} & \mcell{\underline{26.4}}{3.9}{2.1}{41.4} & \mcell{\underline{23.0}}{1.0}{17.2}{28.3} \\
\midrule
\multirow{30}{*}{\rotatebox[origin=c]{90}{FGADR}} & U-Net (R50) & \mcell{22.5}{2.5}{16.0}{28.8} & \mcell{44.1}{4.7}{22.0}{57.7} & \mcell{35.5}{3.7}{19.1}{50.8} & \mcell{\underline{5.9}}{3.8}{0.4}{19.5} & \mcell{4.7}{2.6}{1.8}{8.2} & \mcell{21.2}{1.8}{14.8}{25.8} & \mcell{28.7}{2.4}{14.8}{38.5} & \mcell{44.2}{3.8}{26.1}{58.0} & \mcell{\underline{8.9}}{3.2}{0.0}{18.3} & \mcell{3.3}{1.8}{1.1}{6.0} \\
 & U-Net++ (R50) & \mcell{23.3}{2.3}{17.4}{28.4} & \mcell{50.3}{3.2}{30.0}{61.8} & \mcell{37.2}{4.0}{19.9}{53.3} & \mcell{\underline{2.6}}{1.6}{0.2}{11.6} & \mcell{2.9}{2.1}{0.7}{6.4} & \mcell{18.6}{1.6}{13.1}{22.4} & \mcell{26.4}{3.9}{13.8}{35.4} & \mcell{39.5}{7.1}{22.9}{53.5} & \mcell{\underline{6.0}}{3.7}{0.0}{15.3} & \mcell{2.3}{0.8}{0.8}{4.6} \\
 & DeepLabV3+ (R50) & \mcell{23.6}{1.7}{17.5}{29.2} & \mcell{51.7}{1.2}{29.8}{64.7} & \mcell{36.9}{1.6}{21.6}{51.5} & \mcell{\underline{3.2}}{2.9}{0.2}{15.5} & \mcell{2.8}{2.3}{0.6}{5.6} & \mcell{20.2}{1.2}{14.6}{23.6} & \mcell{31.9}{1.7}{15.7}{40.8} & \mcell{\underline{45.7}}{1.7}{27.5}{57.0} & \mcell{\underline{1.9}}{2.8}{0.0}{7.6} & \mcell{1.2}{1.2}{0.3}{2.9} \\
 & FPN (R50) & \mcell{23.4}{3.6}{16.6}{28.9} & \mcell{55.8}{3.5}{30.8}{68.8} & \mcell{29.8}{7.3}{13.8}{45.7} & \mcell{\underline{4.0}}{2.4}{0.2}{15.1} & \mcell{3.8}{1.8}{1.9}{6.6} & \mcell{21.5}{2.0}{15.3}{25.3} & \mcell{\underline{46.1}}{5.2}{26.0}{57.3} & \mcell{37.7}{6.5}{19.0}{52.1} & \mcell{\underline{2.0}}{3.0}{0.0}{7.5} & \mcell{0.3}{0.3}{0.0}{1.2} \\
 & nnU-Net (2D) & \mcell{\textbf{37.7}}{0.9}{30.7}{43.8} & \mcell{\textbf{70.3}}{2.5}{52.6}{79.2} & \mcell{\textbf{51.3}}{0.6}{34.6}{64.8} & \mcell{\textbf{14.0}}{3.3}{0.7}{33.8} & \mcell{\textbf{15.3}}{2.7}{11.1}{20.0} & \mcell{\textbf{34.8}}{0.3}{27.3}{39.7} & \mcell{\underline{48.4}}{1.6}{34.7}{56.6} & \mcell{\textbf{54.4}}{0.1}{42.2}{63.4} & \mcell{\textbf{25.3}}{1.9}{0.0}{43.6} & \mcell{\underline{10.9}}{0.1}{7.9}{14.9} \\
\cmidrule(l){2-12}
 & SegFormer & \mcell{25.4}{1.9}{18.1}{32.5} & \mcell{51.1}{1.5}{28.7}{64.3} & \mcell{36.5}{5.7}{21.3}{54.0} & \mcell{\underline{10.3}}{1.3}{0.1}{29.3} & \mcell{3.8}{1.3}{1.9}{6.3} & \mcell{\underline{27.8}}{5.1}{17.7}{36.1} & \mcell{\underline{47.9}}{3.8}{29.5}{57.9} & \mcell{\underline{36.9}}{16.1}{15.4}{57.7} & \mcell{\underline{19.7}}{0.4}{0.0}{41.3} & \mcell{6.8}{1.3}{3.7}{10.1} \\
 & UPerNet (Swin-T) & \mcell{25.5}{1.1}{19.4}{31.1} & \mcell{53.6}{2.3}{31.9}{67.9} & \mcell{41.1}{2.0}{24.4}{55.5} & \mcell{\underline{3.8}}{2.2}{0.2}{16.5} & \mcell{3.6}{1.8}{1.8}{6.1} & \mcell{21.0}{0.5}{15.6}{24.8} & \mcell{31.4}{0.7}{19.6}{37.7} & \mcell{\underline{46.0}}{3.6}{27.6}{58.5} & \mcell{\underline{5.3}}{4.6}{0.0}{16.8} & \mcell{1.5}{2.4}{0.0}{4.1} \\
 & SUNet (R50, IN) & \mcell{24.5}{0.8}{17.8}{29.6} & \mcell{49.6}{2.1}{28.8}{62.2} & \mcell{36.0}{1.6}{18.7}{51.5} & \mcell{\underline{7.5}}{1.8}{0.1}{18.4} & \mcell{4.8}{0.2}{2.9}{7.6} & \mcell{26.0}{2.2}{19.2}{31.1} & \mcell{36.8}{5.3}{23.7}{45.9} & \mcell{\underline{45.6}}{1.1}{27.9}{57.3} & \mcell{\underline{14.9}}{1.8}{0.2}{27.6} & \mcell{6.7}{1.1}{4.0}{9.9} \\
 & SUNet (ViT-L, IN) & \mcell{26.4}{2.8}{19.1}{32.7} & \mcell{53.5}{3.7}{32.1}{65.2} & \mcell{39.1}{1.5}{21.1}{53.9} & \mcell{\underline{9.4}}{6.6}{0.5}{27.3} & \mcell{3.8}{1.5}{2.3}{5.8} & \mcell{26.7}{2.5}{20.2}{31.8} & \mcell{38.6}{1.2}{27.2}{44.1} & \mcell{47.5}{1.1}{30.7}{58.5} & \mcell{\underline{17.2}}{9.1}{1.2}{35.4} & \mcell{3.6}{2.4}{1.2}{6.3} \\
 & SUNet (Swin-T, IN) & \mcell{23.7}{1.7}{17.5}{28.9} & \mcell{46.3}{5.4}{26.4}{60.7} & \mcell{40.6}{3.8}{23.8}{55.4} & \mcell{\underline{5.1}}{2.3}{0.2}{15.6} & \mcell{2.9}{0.2}{1.4}{4.7} & \mcell{24.5}{1.3}{18.5}{28.9} & \mcell{\underline{37.0}}{5.2}{21.4}{50.2} & \mcell{\underline{50.6}}{1.4}{35.2}{61.3} & \mcell{\underline{6.3}}{0.4}{0.0}{15.7} & \mcell{4.2}{0.4}{1.7}{6.7} \\
\cmidrule(l){2-12}
 & SUNet (R50, FLAIR) & \mcell{24.6}{3.2}{17.8}{30.4} & \mcell{51.1}{3.9}{30.1}{63.6} & \mcell{35.5}{4.2}{18.7}{51.1} & \mcell{\underline{7.5}}{4.3}{0.2}{20.4} & \mcell{4.1}{1.7}{2.1}{7.0} & \mcell{24.4}{5.6}{16.8}{31.3} & \mcell{\underline{41.8}}{5.9}{27.5}{50.5} & \mcell{33.4}{20.1}{12.6}{52.9} & \mcell{\underline{15.7}}{4.8}{0.0}{30.1} & \mcell{6.6}{3.3}{2.9}{10.8} \\
 & SUNet (ViT-L, RETFound) & \mcell{29.9}{0.8}{22.6}{35.8} & \mcell{57.3}{4.3}{35.5}{69.7} & \mcell{41.9}{1.4}{24.6}{57.0} & \mcell{\underline{13.8}}{4.1}{0.9}{30.7} & \mcell{6.7}{2.0}{3.4}{10.3} & \mcell{\underline{30.0}}{1.4}{21.9}{35.8} & \mcell{\underline{44.0}}{3.2}{25.8}{56.3} & \mcell{\underline{51.1}}{2.0}{34.8}{62.4} & \mcell{\underline{19.8}}{5.0}{0.0}{39.1} & \mcell{5.3}{1.8}{2.6}{8.1} \\
 & SUNet (ViT-B, MedSAM) & \mcell{27.0}{0.5}{20.8}{32.7} & \mcell{51.4}{4.4}{32.8}{63.5} & \mcell{37.5}{4.6}{23.0}{50.5} & \mcell{\underline{11.6}}{6.3}{0.6}{29.2} & \mcell{7.6}{0.5}{5.1}{10.5} & \mcell{\underline{31.7}}{1.1}{24.6}{37.1} & \mcell{\textbf{53.3}}{2.9}{36.4}{62.1} & \mcell{\underline{46.4}}{5.3}{31.6}{55.8} & \mcell{\underline{13.9}}{4.3}{0.0}{33.4} & \mcell{\textbf{13.0}}{2.4}{8.8}{17.1} \\
 & SUNet (Swin-B, RetSAM)$^\S$ & \mcell{24.0}{2.8}{17.9}{29.4} & \mcell{48.4}{3.0}{31.0}{61.6} & \mcell{36.9}{8.5}{19.2}{53.1} & \mcell{\underline{5.9}}{3.7}{0.2}{17.6} & \mcell{4.8}{1.1}{2.9}{7.3} & \mcell{23.8}{3.2}{16.6}{28.7} & \mcell{\underline{42.5}}{2.1}{23.8}{56.3} & \mcell{\underline{46.1}}{8.3}{27.6}{59.0} & \mcell{\underline{3.7}}{5.0}{0.0}{14.3} & \mcell{2.8}{1.5}{1.1}{5.2} \\
 & RetSAM (Swin-B, own dec.)$^\S$ & \mcell{28.9}{1.4}{21.9}{34.3} & \mcell{54.7}{2.4}{33.1}{66.7} & \mcell{44.5}{2.0}{26.9}{59.7} & \mcell{\underline{9.5}}{2.1}{0.3}{23.9} & \mcell{7.0}{0.8}{4.6}{9.9} & \mcell{27.0}{0.6}{20.3}{31.8} & \mcell{\underline{42.4}}{4.7}{24.5}{53.5} & \mcell{\underline{53.1}}{1.1}{36.9}{64.2} & \mcell{\underline{10.7}}{2.5}{0.0}{26.7} & \mcell{2.0}{2.6}{0.2}{5.2} \\
\bottomrule
\end{tabular}}
\end{table}
        \begin{table}[H]
\centering
\caption{External evaluation on e-ophtha (EX: 82 images, 47 with EX; MA: 381, 148 with MA): AUPR and Dice (\%), mean $\pm$ SD over three seeds, 95\% CI below. Bold: best per column and training set; underlined: not significantly different from it (two-sided paired bootstrap, Holm-adjusted $p \geq 0.05$).}
\label{tab:results-final-ood-eophtha-ci}
\tabfont
\fitpage{%
\begin{tabular}{ll *{6}{c}}
\toprule
 &  & \multicolumn{3}{c}{AUPR} & \multicolumn{3}{c}{Dice} \\
\cmidrule(lr){3-5}\cmidrule(lr){6-8}
 & Model & mAUPR & EX & MA & mDice & EX & MA \\
\midrule
\multirow{30}{*}{\rotatebox[origin=c]{90}{IDRiD}} & U-Net (R50) & \mcell{37.9}{1.4}{33.2}{43.4} & \mcell{43.0}{2.8}{34.3}{53.2} & \mcell{\textbf{32.8}}{0.7}{29.4}{36.6} & \mcell{13.6}{9.2}{5.6}{23.9} & \mcell{25.3}{17.2}{10.1}{44.9} & \mcell{1.9}{1.3}{0.8}{3.8} \\
 & U-Net++ (R50) & \mcell{38.2}{1.4}{34.0}{42.8} & \mcell{45.1}{2.6}{37.6}{53.2} & \mcell{\underline{31.3}}{1.4}{27.7}{35.0} & \mcell{11.4}{6.1}{5.5}{19.7} & \mcell{21.4}{11.8}{9.9}{37.9} & \mcell{1.4}{0.5}{0.9}{2.3} \\
 & DeepLabV3+ (R50) & \mcell{\underline{43.3}}{2.4}{38.6}{47.5} & \mcell{\underline{58.6}}{2.6}{50.3}{65.2} & \mcell{28.0}{2.4}{24.3}{31.9} & \mcell{39.3}{5.2}{33.1}{45.6} & \mcell{\underline{56.0}}{2.9}{47.8}{62.6} & \mcell{22.6}{7.8}{14.1}{31.4} \\
 & FPN (R50) & \mcell{42.2}{1.9}{38.3}{45.7} & \mcell{\underline{55.6}}{3.4}{48.1}{61.7} & \mcell{28.7}{0.8}{25.7}{32.0} & \mcell{42.3}{2.4}{38.2}{45.5} & \mcell{\underline{54.7}}{3.1}{47.4}{59.8} & \mcell{30.0}{3.1}{26.0}{33.4} \\
 & nnU-Net (2D) & \mcell{\textbf{46.2}}{0.5}{41.3}{50.6} & \mcell{\underline{59.9}}{0.9}{50.4}{67.7} & \mcell{\underline{32.6}}{1.0}{29.4}{36.2} & \mcell{\textbf{50.7}}{0.8}{45.5}{54.6} & \mcell{\textbf{60.5}}{1.1}{50.7}{68.0} & \mcell{\textbf{40.8}}{0.7}{38.6}{43.0} \\
\cmidrule(l){2-8}
 & SegFormer & \mcell{\underline{43.1}}{2.7}{38.1}{47.6} & \mcell{\underline{59.6}}{2.2}{51.2}{67.0} & \mcell{26.6}{3.2}{22.5}{30.8} & \mcell{27.8}{15.1}{14.0}{43.8} & \mcell{44.1}{15.6}{25.6}{60.6} & \mcell{11.5}{15.8}{1.3}{29.0} \\
 & UPerNet (Swin-T) & \mcell{32.9}{2.5}{28.5}{37.9} & \mcell{46.0}{1.8}{37.9}{54.6} & \mcell{19.8}{4.8}{14.9}{24.9} & \mcell{12.2}{1.4}{7.5}{19.9} & \mcell{23.3}{2.7}{13.9}{38.6} & \mcell{1.2}{0.2}{0.8}{1.9} \\
 & SUNet (R50, IN) & \mcell{38.3}{0.5}{34.5}{42.4} & \mcell{45.3}{0.8}{38.4}{52.4} & \mcell{\underline{31.3}}{0.6}{27.8}{35.3} & \mcell{17.0}{3.7}{12.0}{22.4} & \mcell{25.9}{7.0}{15.8}{36.5} & \mcell{8.2}{5.2}{3.0}{14.3} \\
 & SUNet (ViT-L, IN) & \mcell{32.5}{1.9}{27.8}{37.0} & \mcell{51.6}{1.3}{42.7}{59.6} & \mcell{13.5}{2.4}{10.3}{17.0} & \mcell{22.8}{1.3}{17.3}{28.0} & \mcell{35.6}{2.6}{24.9}{45.8} & \mcell{9.9}{0.3}{8.1}{11.7} \\
 & SUNet (Swin-T, IN) & \mcell{41.5}{0.6}{37.7}{45.2} & \mcell{51.4}{0.7}{44.6}{57.9} & \mcell{\underline{31.6}}{1.9}{27.9}{35.7} & \mcell{29.1}{8.9}{19.7}{38.8} & \mcell{41.5}{3.4}{30.5}{51.3} & \mcell{16.8}{15.2}{6.1}{33.9} \\
\cmidrule(l){2-8}
 & SUNet (R50, FLAIR) & \mcell{37.5}{1.8}{33.6}{41.8} & \mcell{47.2}{1.8}{40.2}{54.3} & \mcell{27.9}{2.0}{24.2}{31.9} & \mcell{16.2}{2.7}{11.3}{22.0} & \mcell{24.2}{2.8}{15.7}{34.4} & \mcell{8.2}{7.6}{2.7}{16.5} \\
 & SUNet (ViT-L, RETFound) & \mcell{38.3}{3.0}{33.5}{42.9} & \mcell{52.7}{0.8}{45.7}{59.2} & \mcell{23.9}{5.4}{18.1}{29.8} & \mcell{25.6}{1.7}{20.3}{30.4} & \mcell{34.2}{3.5}{24.0}{43.6} & \mcell{17.1}{1.3}{14.8}{19.4} \\
 & SUNet (ViT-B, MedSAM) & \mcell{39.3}{1.7}{34.8}{43.9} & \mcell{52.6}{2.8}{44.3}{60.7} & \mcell{26.0}{2.4}{22.1}{30.0} & \mcell{33.0}{2.3}{27.0}{38.3} & \mcell{41.8}{0.5}{30.9}{51.8} & \mcell{24.2}{5.2}{19.0}{28.7} \\
 & SUNet (Swin-B, RetSAM) & \mcell{39.8}{1.3}{35.9}{43.9} & \mcell{50.8}{1.8}{43.4}{57.4} & \mcell{28.9}{0.9}{25.5}{32.6} & \mcell{26.5}{5.5}{18.8}{33.5} & \mcell{39.9}{6.6}{27.6}{50.4} & \mcell{13.1}{4.5}{8.2}{19.3} \\
 & RetSAM (Swin-B, own dec.) & \mcell{\underline{46.0}}{1.9}{41.7}{49.9} & \mcell{\textbf{60.7}}{2.3}{53.1}{66.9} & \mcell{\underline{31.3}}{2.4}{27.6}{35.5} & \mcell{39.5}{3.2}{33.2}{45.6} & \mcell{\underline{55.2}}{1.4}{44.7}{63.1} & \mcell{23.9}{6.2}{16.0}{32.2} \\
\midrule
\multirow{30}{*}{\rotatebox[origin=c]{90}{DDR}} & U-Net (R50) & \mcell{\underline{45.7}}{1.9}{39.2}{51.4} & \mcell{\underline{62.6}}{3.0}{51.0}{72.0} & \mcell{28.8}{1.1}{24.8}{33.0} & \mcell{47.7}{1.6}{42.9}{51.4} & \mcell{56.9}{2.3}{48.6}{63.3} & \mcell{38.5}{0.9}{35.2}{41.7} \\
 & U-Net++ (R50) & \mcell{\underline{44.6}}{2.6}{38.0}{50.2} & \mcell{\underline{61.2}}{2.9}{50.0}{70.6} & \mcell{\underline{28.1}}{2.4}{23.8}{32.8} & \mcell{47.5}{1.7}{42.6}{51.4} & \mcell{56.2}{2.0}{47.9}{62.9} & \mcell{38.7}{1.6}{35.2}{42.0} \\
 & DeepLabV3+ (R50) & \mcell{41.5}{0.9}{35.4}{46.8} & \mcell{59.2}{1.4}{48.4}{68.9} & \mcell{23.7}{1.5}{20.2}{27.5} & \mcell{44.5}{0.9}{39.7}{48.4} & \mcell{54.6}{1.5}{46.3}{61.6} & \mcell{34.4}{0.8}{31.5}{37.3} \\
 & FPN (R50) & \mcell{35.2}{5.9}{27.6}{42.6} & \mcell{\underline{62.1}}{0.6}{50.8}{71.2} & \mcell{8.4}{11.3}{1.1}{21.1} & \mcell{35.4}{6.9}{28.2}{42.7} & \mcell{55.8}{0.7}{47.7}{62.4} & \mcell{15.1}{13.5}{5.5}{30.0} \\
 & nnU-Net (2D) & \mcell{\textbf{47.9}}{1.4}{43.0}{52.3} & \mcell{\underline{64.3}}{0.5}{55.5}{71.5} & \mcell{\underline{31.6}}{2.4}{27.8}{35.5} & \mcell{\underline{50.9}}{0.8}{47.1}{53.8} & \mcell{\underline{60.9}}{0.7}{53.7}{65.7} & \mcell{\underline{40.9}}{0.9}{38.6}{43.1} \\
\cmidrule(l){2-8}
 & SegFormer & \mcell{\underline{46.2}}{1.1}{41.0}{50.8} & \mcell{\underline{61.4}}{1.2}{52.3}{69.2} & \mcell{\underline{30.9}}{1.2}{27.2}{34.8} & \mcell{48.5}{0.6}{44.7}{51.4} & \mcell{58.0}{0.8}{51.3}{63.0} & \mcell{39.0}{0.5}{36.0}{41.8} \\
 & UPerNet (Swin-T) & \mcell{\underline{45.3}}{0.3}{40.1}{50.0} & \mcell{\underline{62.5}}{0.7}{52.8}{70.7} & \mcell{28.1}{0.1}{24.5}{31.9} & \mcell{47.4}{0.4}{43.4}{50.6} & \mcell{58.2}{1.1}{51.1}{63.8} & \mcell{36.6}{0.3}{33.5}{39.4} \\
 & SUNet (R50, IN) & \mcell{\underline{44.1}}{0.9}{39.3}{48.4} & \mcell{57.3}{2.2}{48.5}{64.6} & \mcell{\underline{31.0}}{0.3}{27.2}{35.2} & \mcell{\underline{49.7}}{0.7}{46.1}{52.6} & \mcell{58.2}{1.3}{51.8}{63.0} & \mcell{\underline{41.2}}{0.6}{38.1}{44.2} \\
 & SUNet (ViT-L, IN) & \mcell{\underline{44.8}}{0.4}{39.4}{49.1} & \mcell{\underline{64.9}}{0.5}{55.1}{72.3} & \mcell{24.7}{0.7}{21.4}{28.1} & \mcell{48.2}{0.2}{44.3}{51.2} & \mcell{\underline{61.3}}{0.4}{54.4}{66.6} & \mcell{35.1}{0.5}{32.4}{37.7} \\
 & SUNet (Swin-T, IN) & \mcell{\underline{43.5}}{1.2}{38.9}{47.4} & \mcell{57.7}{1.1}{49.9}{63.7} & \mcell{\underline{29.2}}{1.2}{24.9}{33.8} & \mcell{47.9}{0.5}{44.8}{50.4} & \mcell{56.9}{0.5}{51.9}{60.4} & \mcell{38.9}{0.8}{35.3}{42.2} \\
\cmidrule(l){2-8}
 & SUNet (R50, FLAIR) & \mcell{\underline{46.0}}{2.0}{41.4}{50.1} & \mcell{\underline{60.3}}{2.2}{52.2}{66.7} & \mcell{\underline{31.6}}{1.8}{27.4}{36.0} & \mcell{\textbf{51.3}}{0.5}{48.0}{53.7} & \mcell{\underline{60.5}}{0.2}{55.0}{64.3} & \mcell{\textbf{42.0}}{1.1}{38.6}{45.0} \\
 & SUNet (ViT-L, RETFound) & \mcell{\underline{47.0}}{0.5}{41.9}{51.4} & \mcell{\textbf{65.0}}{0.5}{55.4}{72.5} & \mcell{29.0}{0.8}{25.1}{33.2} & \mcell{\underline{50.4}}{0.2}{46.4}{53.7} & \mcell{\textbf{62.6}}{0.2}{55.3}{68.1} & \mcell{38.3}{0.5}{35.2}{41.2} \\
 & SUNet (ViT-B, MedSAM) & \mcell{\underline{46.7}}{0.8}{42.3}{50.5} & \mcell{\underline{63.8}}{1.0}{55.8}{70.0} & \mcell{\underline{29.6}}{0.9}{26.1}{33.6} & \mcell{\underline{50.9}}{0.2}{47.6}{53.6} & \mcell{\underline{60.8}}{0.5}{54.9}{65.0} & \mcell{\underline{40.9}}{0.4}{38.2}{43.8} \\
 & SUNet (Swin-B, RetSAM) & \mcell{\underline{45.3}}{0.4}{39.9}{50.0} & \mcell{\underline{61.2}}{0.6}{51.6}{69.0} & \mcell{29.4}{0.7}{25.3}{33.8} & \mcell{\underline{49.3}}{1.5}{44.8}{52.8} & \mcell{59.8}{0.4}{52.6}{65.4} & \mcell{\underline{38.8}}{2.6}{34.4}{42.7} \\
 & RetSAM (Swin-B, own dec.) & \mcell{\underline{47.7}}{0.7}{42.5}{52.4} & \mcell{\underline{63.6}}{1.8}{53.9}{71.9} & \mcell{\textbf{31.9}}{0.3}{28.1}{36.3} & \mcell{\underline{50.6}}{0.3}{46.7}{53.6} & \mcell{60.4}{0.5}{53.4}{65.5} & \mcell{\underline{40.8}}{0.6}{37.7}{44.0} \\
\midrule
\multirow{30}{*}{\rotatebox[origin=c]{90}{FGADR}} & U-Net (R50) & \mcell{21.8}{7.2}{14.9}{29.9} & \mcell{42.5}{13.0}{29.5}{57.1} & \mcell{1.1}{1.4}{0.3}{3.1} & \mcell{22.7}{7.0}{15.1}{30.5} & \mcell{41.5}{9.3}{28.6}{52.9} & \mcell{4.0}{4.7}{1.0}{9.2} \\
 & U-Net++ (R50) & \mcell{24.9}{1.5}{21.4}{28.2} & \mcell{49.4}{3.0}{42.3}{56.0} & \mcell{0.4}{0.4}{0.0}{0.9} & \mcell{24.9}{0.8}{22.2}{27.5} & \mcell{47.9}{2.5}{42.5}{53.5} & \mcell{1.8}{1.5}{0.1}{3.6} \\
 & DeepLabV3+ (R50) & \mcell{22.8}{2.9}{17.7}{27.2} & \mcell{44.6}{5.1}{34.8}{53.2} & \mcell{0.9}{1.0}{0.1}{2.2} & \mcell{22.5}{2.5}{17.6}{26.0} & \mcell{44.5}{5.2}{34.6}{51.7} & \mcell{0.4}{0.4}{0.1}{1.0} \\
 & FPN (R50) & \mcell{26.3}{1.9}{20.8}{31.1} & \mcell{51.7}{3.4}{40.8}{61.1} & \mcell{0.8}{0.5}{0.3}{1.7} & \mcell{26.8}{1.1}{22.8}{30.5} & \mcell{52.9}{1.8}{44.8}{60.1} & \mcell{0.8}{0.5}{0.1}{1.7} \\
 & nnU-Net (2D) & \mcell{\textbf{40.3}}{0.7}{35.8}{44.4} & \mcell{\textbf{67.6}}{1.9}{58.7}{75.1} & \mcell{\textbf{13.0}}{0.9}{10.5}{16.0} & \mcell{\textbf{44.6}}{0.2}{40.3}{48.3} & \mcell{\textbf{66.1}}{0.5}{58.1}{72.8} & \mcell{\textbf{23.1}}{0.5}{20.2}{26.1} \\
\cmidrule(l){2-8}
 & SegFormer & \mcell{27.2}{1.7}{22.8}{31.6} & \mcell{51.6}{3.5}{42.7}{60.1} & \mcell{2.8}{0.1}{2.0}{3.9} & \mcell{28.0}{3.5}{22.3}{32.7} & \mcell{53.2}{3.9}{43.2}{60.6} & \mcell{2.7}{3.7}{0.3}{6.7} \\
 & UPerNet (Swin-T) & \mcell{24.0}{1.4}{20.0}{27.7} & \mcell{46.9}{1.5}{39.0}{54.2} & \mcell{1.1}{1.7}{0.0}{2.8} & \mcell{26.0}{3.4}{22.0}{29.8} & \mcell{49.4}{2.5}{43.2}{54.7} & \mcell{2.5}{4.3}{0.0}{6.6} \\
 & SUNet (R50, IN) & \mcell{27.3}{1.7}{23.3}{31.1} & \mcell{48.9}{2.5}{41.7}{55.9} & \mcell{5.7}{1.0}{4.0}{7.6} & \mcell{32.6}{1.8}{29.3}{35.5} & \mcell{51.9}{2.3}{46.4}{56.7} & \mcell{13.4}{1.3}{10.9}{16.0} \\
 & SUNet (ViT-L, IN) & \mcell{28.2}{2.8}{24.1}{32.7} & \mcell{52.5}{3.5}{45.3}{60.1} & \mcell{3.8}{2.2}{2.0}{6.5} & \mcell{32.6}{3.3}{28.6}{36.8} & \mcell{54.3}{2.5}{48.4}{59.9} & \mcell{10.9}{4.1}{7.0}{15.6} \\
 & SUNet (Swin-T, IN) & \mcell{22.8}{1.7}{18.8}{26.9} & \mcell{42.3}{2.5}{34.3}{49.7} & \mcell{3.4}{1.0}{2.1}{4.9} & \mcell{24.5}{2.0}{20.0}{28.8} & \mcell{42.2}{4.6}{33.3}{50.5} & \mcell{6.8}{0.8}{5.0}{9.3} \\
\cmidrule(l){2-8}
 & SUNet (R50, FLAIR) & \mcell{28.4}{1.4}{24.0}{32.4} & \mcell{53.0}{1.8}{44.2}{60.6} & \mcell{3.8}{1.1}{2.5}{5.5} & \mcell{32.4}{0.9}{28.9}{35.0} & \mcell{55.6}{2.1}{48.9}{60.6} & \mcell{9.2}{0.2}{7.4}{11.2} \\
 & SUNet (ViT-L, RETFound) & \mcell{33.7}{1.0}{29.1}{37.9} & \mcell{62.4}{1.9}{53.1}{70.2} & \mcell{5.1}{1.0}{3.6}{7.1} & \mcell{36.7}{0.9}{32.2}{40.6} & \mcell{62.7}{1.0}{54.3}{69.7} & \mcell{10.7}{2.2}{7.5}{14.2} \\
 & SUNet (ViT-B, MedSAM) & \mcell{27.2}{2.6}{23.6}{31.5} & \mcell{47.7}{5.6}{40.5}{56.7} & \mcell{6.6}{0.6}{5.1}{8.3} & \mcell{29.1}{5.2}{23.2}{35.6} & \mcell{46.2}{8.5}{35.7}{57.6} & \mcell{11.9}{2.0}{9.5}{14.6} \\
 & SUNet (Swin-B, RetSAM) & \mcell{25.9}{2.2}{20.9}{31.2} & \mcell{50.4}{3.7}{40.2}{60.1} & \mcell{1.5}{1.0}{0.5}{3.0} & \mcell{28.8}{2.6}{23.6}{33.7} & \mcell{52.6}{5.3}{42.0}{61.5} & \mcell{5.1}{1.4}{3.2}{7.9} \\
 & RetSAM (Swin-B, own dec.) & \mcell{29.0}{1.1}{23.7}{33.9} & \mcell{56.0}{2.8}{45.3}{65.4} & \mcell{2.0}{0.9}{0.9}{3.4} & \mcell{29.0}{4.9}{22.7}{34.6} & \mcell{55.0}{7.6}{44.1}{65.0} & \mcell{3.0}{3.7}{0.4}{7.2} \\
\bottomrule
\end{tabular}}
\end{table}

    \section{Pooled training sets}
        \label{app:pooled}
        \begin{table}[H]
\centering
\tabfont
\setlength{\tabcolsep}{\tabsep}
\caption{mAUPR (\%) of five models after training on each dataset or on the pooled training sets (Pooled), with 95\% CIs below. Shaded: the test set's own training split. Within each model, bold: best training source per column; underlined: not significantly different from it (two-sided paired bootstrap, Holm-adjusted $p \geq 0.05$). \S: test images in RetSAM's pretraining data.}
\label{tab:combined-matrix}
\fitwidth{%
\begin{tabular}{ll ccc ccc}
\toprule
 & & \multicolumn{3}{c}{In-domain test sets} & \multicolumn{3}{c}{External test sets} \\
\cmidrule(lr){3-5}\cmidrule(lr){6-8}
Model & Trained on & IDRiD & DDR$^\S$ & FGADR & DIARETDB1$^\S$ & e-ophtha & MAPLES-DR$^\S$ \\
\midrule
nnU-Net (2D) & IDRiD & \indom \cicell{59.1}{54.3}{63.8} & \cicell{25.3}{22.5}{28.9} & \cicell{22.2}{20.0}{24.6} & \cicell{20.2}{16.1}{24.0} & \cicell{46.2}{41.3}{50.6} & \cicell{34.2}{26.9}{39.9} \\
 & DDR & \cicell{53.5}{46.5}{58.8} & \indom \cicell{\underline{44.6}}{39.8}{49.3} & \cicell{26.3}{23.7}{28.9} & \cicell{\underline{29.7}}{25.2}{33.2} & \cicell{47.9}{43.0}{52.3} & \cicell{38.8}{31.2}{44.4} \\
 & FGADR & \cicell{54.4}{48.4}{58.4} & \cicell{29.9}{25.7}{34.6} & \indom \cicell{\underline{45.0}}{41.8}{48.0} & \cicell{\textbf{32.7}}{25.5}{38.4} & \cicell{40.3}{35.8}{44.4} & \cicell{37.7}{30.7}{43.8} \\
 & Pooled & \indom \cicell{\textbf{67.5}}{61.5}{71.3} & \indom \cicell{\textbf{45.1}}{41.0}{49.0} & \indom \cicell{\textbf{45.1}}{42.2}{47.9} & \cicell{\underline{32.1}}{27.0}{36.2} & \cicell{\textbf{54.9}}{50.7}{58.7} & \cicell{\textbf{47.0}}{38.9}{53.1} \\
\midrule
SegFormer & IDRiD & \indom \cicell{\textbf{65.8}}{59.6}{69.5} & \cicell{25.5}{21.3}{30.7} & \cicell{25.7}{22.8}{28.7} & \cicell{19.6}{14.2}{25.8} & \cicell{43.1}{38.1}{47.6} & \cicell{32.1}{24.3}{38.8} \\
 & DDR & \cicell{58.5}{52.1}{62.8} & \indom \cicell{\textbf{42.4}}{38.9}{46.1} & \cicell{25.1}{22.2}{28.1} & \cicell{\underline{26.2}}{20.9}{30.0} & \cicell{\underline{46.2}}{41.0}{50.8} & \cicell{36.1}{29.1}{41.8} \\
 & FGADR & \cicell{44.7}{36.8}{50.6} & \cicell{24.6}{20.4}{29.4} & \indom \cicell{\underline{44.2}}{41.2}{47.1} & \cicell{15.9}{8.3}{22.9} & \cicell{27.2}{22.8}{31.6} & \cicell{25.4}{18.1}{32.5} \\
 & Pooled & \indom \cicell{\underline{63.8}}{56.7}{68.2} & \indom \cicell{\underline{41.9}}{38.0}{45.5} & \indom \cicell{\textbf{44.4}}{41.3}{47.4} & \cicell{\textbf{29.4}}{24.0}{33.4} & \cicell{\textbf{47.6}}{43.9}{50.9} & \cicell{\textbf{39.8}}{31.7}{45.8} \\
\midrule
SUNet (R50, FLAIR) & IDRiD & \indom \cicell{55.8}{51.3}{60.1} & \cicell{18.1}{15.5}{21.7} & \cicell{12.8}{11.0}{14.8} & \cicell{11.3}{8.6}{13.9} & \cicell{37.5}{33.6}{41.8} & \cicell{27.2}{21.1}{32.0} \\
 & DDR & \cicell{53.3}{47.4}{57.6} & \indom \cicell{\underline{36.4}}{32.6}{40.7} & \cicell{15.3}{12.2}{18.5} & \cicell{24.4}{19.6}{29.5} & \cicell{46.0}{41.4}{50.1} & \cicell{\underline{33.0}}{25.1}{39.8} \\
 & FGADR & \cicell{34.6}{30.1}{39.3} & \cicell{19.3}{15.5}{24.2} & \indom \cicell{\underline{41.8}}{39.2}{44.3} & \cicell{\underline{28.6}}{20.6}{34.5} & \cicell{28.4}{24.0}{32.4} & \cicell{24.6}{17.8}{30.4} \\
 & Pooled & \indom \cicell{\textbf{62.3}}{55.1}{67.3} & \indom \cicell{\textbf{37.2}}{33.7}{41.1} & \indom \cicell{\textbf{42.3}}{39.9}{44.7} & \cicell{\textbf{32.8}}{27.5}{37.3} & \cicell{\textbf{49.9}}{45.1}{54.4} & \cicell{\textbf{35.9}}{29.3}{42.2} \\
\midrule
SUNet (ViT-L, RETFound) & IDRiD & \indom \cicell{51.3}{45.9}{56.0} & \cicell{20.0}{17.2}{23.5} & \cicell{14.3}{12.4}{16.3} & \cicell{9.4}{6.7}{12.0} & \cicell{38.3}{33.5}{42.9} & \cicell{27.3}{20.9}{32.5} \\
 & DDR & \cicell{50.3}{43.6}{55.5} & \indom \cicell{33.9}{30.4}{37.9} & \cicell{19.7}{17.2}{22.3} & \cicell{25.2}{19.7}{29.3} & \cicell{47.0}{41.9}{51.4} & \cicell{34.7}{27.0}{40.4} \\
 & FGADR & \cicell{43.5}{36.8}{49.0} & \cicell{27.1}{23.3}{31.2} & \indom \cicell{\underline{40.2}}{37.4}{42.8} & \cicell{\underline{28.2}}{24.1}{32.3} & \cicell{33.7}{29.1}{37.9} & \cicell{29.9}{22.6}{35.8} \\
 & Pooled & \indom \cicell{\textbf{63.0}}{55.3}{68.1} & \indom \cicell{\textbf{38.4}}{34.4}{42.7} & \indom \cicell{\textbf{40.8}}{38.1}{43.5} & \cicell{\textbf{32.5}}{27.5}{37.0} & \cicell{\textbf{49.8}}{45.0}{54.0} & \cicell{\textbf{37.5}}{30.1}{43.2} \\
\midrule
RetSAM (Swin-B, own dec.) & IDRiD & \indom \cicell{\underline{59.6}}{55.2}{63.5} & \cicell{24.8}{21.3}{29.1} & \cicell{19.6}{17.1}{22.4} & \cicell{16.4}{12.4}{19.8} & \cicell{\underline{46.0}}{41.7}{49.9} & \cicell{\underline{31.0}}{23.6}{36.2} \\
 & DDR & \cicell{56.4}{49.4}{61.6} & \indom \cicell{\textbf{42.2}}{38.3}{46.4} & \cicell{24.0}{21.1}{27.3} & \cicell{\underline{27.5}}{22.4}{31.4} & \cicell{\underline{47.7}}{42.5}{52.4} & \cicell{\underline{34.8}}{27.4}{40.8} \\
 & FGADR & \cicell{45.2}{38.5}{50.9} & \cicell{24.7}{20.4}{29.4} & \indom \cicell{\underline{42.7}}{39.9}{45.6} & \cicell{\textbf{31.3}}{22.9}{37.5} & \cicell{29.0}{23.7}{33.9} & \cicell{28.9}{21.9}{34.3} \\
 & Pooled & \indom \cicell{\textbf{63.4}}{56.9}{67.9} & \indom \cicell{\underline{40.7}}{36.8}{44.8} & \indom \cicell{\textbf{43.0}}{40.2}{45.6} & \cicell{\underline{30.7}}{25.1}{34.9} & \cicell{\textbf{48.5}}{44.0}{52.4} & \cicell{\textbf{36.2}}{28.8}{42.2} \\
\bottomrule
\end{tabular}}
\end{table}
        \begin{table}[H]
\centering
\tabfont
\setlength{\tabcolsep}{\tabsep}
\caption{Relative mAUPR change (\%) of pooled training over the best single-source model of the same architecture (subscript: I: IDRiD, D: DDR, F: FGADR). ns: not significantly different (two-sided paired bootstrap, Holm-adjusted $p \geq 0.05$). \S: as in Table\,\ref{tab:combined-matrix}.}
\label{tab:combined-gain}
\begin{tabular}{l ccc ccc}
\toprule
 & \multicolumn{3}{c}{In-domain test sets} & \multicolumn{3}{c}{External test sets} \\
\cmidrule(lr){2-4}\cmidrule(lr){5-7}
Model & IDRiD & DDR$^\S$ & FGADR & DIARETDB1$^\S$ & e-ophtha & MAPLES-DR$^\S$ \\
\midrule
nnU-Net (2D) & +14.2$_\mathrm{I}$ & +1.1$_\mathrm{D}$\textsuperscript{ns} & +0.2$_\mathrm{F}$\textsuperscript{ns} & $-$1.8$_\mathrm{F}$\textsuperscript{ns} & +14.6$_\mathrm{D}$ & +21.1$_\mathrm{D}$ \\
SegFormer & $-$3.0$_\mathrm{I}$\textsuperscript{ns} & $-$1.2$_\mathrm{D}$\textsuperscript{ns} & +0.5$_\mathrm{F}$\textsuperscript{ns} & +12.2$_\mathrm{D}$\textsuperscript{ns} & +3.0$_\mathrm{D}$\textsuperscript{ns} & +10.2$_\mathrm{D}$ \\
SUNet (R50, FLAIR) & +11.6$_\mathrm{I}$ & +2.2$_\mathrm{D}$\textsuperscript{ns} & +1.2$_\mathrm{F}$\textsuperscript{ns} & +14.7$_\mathrm{F}$\textsuperscript{ns} & +8.5$_\mathrm{D}$ & +8.8$_\mathrm{D}$\textsuperscript{ns} \\
SUNet (ViT-L, RETFound) & +22.8$_\mathrm{I}$ & +13.3$_\mathrm{D}$ & +1.5$_\mathrm{F}$\textsuperscript{ns} & +15.2$_\mathrm{F}$\textsuperscript{ns} & +6.0$_\mathrm{D}$ & +8.1$_\mathrm{D}$ \\
RetSAM (Swin-B, own dec.) & +6.4$_\mathrm{I}$\textsuperscript{ns} & $-$3.6$_\mathrm{D}$\textsuperscript{ns} & +0.7$_\mathrm{F}$\textsuperscript{ns} & $-$1.9$_\mathrm{F}$\textsuperscript{ns} & +1.7$_\mathrm{D}$\textsuperscript{ns} & +4.0$_\mathrm{D}$\textsuperscript{ns} \\
\bottomrule
\end{tabular}
\end{table}
        
\end{document}